%% file: paper.tex
\pdfoutput=1
\documentclass{article}
\PassOptionsToPackage{numbers,sort&compress}{natbib}
\newif\ifpreprint
\ifdefined\submissionmode\preprintfalse\else\preprinttrue\fi
\ifpreprint
  \usepackage{dualverse}
\else
  \usepackage[main]{neurips_2026}
\fi

\usepackage[utf8]{inputenc}
\usepackage[T1]{fontenc}
\ifpreprint\usepackage{lmodern}\fi
\ifpreprint\else
  \usepackage[colorlinks=true,linkcolor=oursblue!85!black,citecolor=oursblue!85!black,urlcolor=oursblue!85!black]{hyperref}
\fi
\usepackage{url}
\usepackage{booktabs}
\usepackage{tabularx}
\usepackage{array}
\usepackage{amsfonts,amsmath,amssymb,amsthm,bm}
\usepackage{nicefrac}
\usepackage{microtype}
\usepackage{xcolor}
\usepackage{graphicx}
\usepackage{multirow}
\usepackage{enumitem}
\usepackage{placeins}
\usepackage{tikz}
\usetikzlibrary{arrows.meta,positioning,calc,fit,backgrounds}
\usepackage[capitalise,noabbrev]{cleveref}

\ifpreprint
  \AtBeginEnvironment{table}{}
  \makeatletter
  \newcommand{\DVHeadSpan}[2]{\multicolumn{#1}{c}{\dv@head{#2}}}
  \newcommand{\DVGroupLine}[1]{\multispan{#1}%
    {\color{DualverseC}\vrule width .5em height\cmidrulewidth}%
    {\color{white}\leaders\hrule height\cmidrulewidth\hfill}%
    {\color{DualverseC}\vrule width .5em height\cmidrulewidth}}
  \newcommand{\DVSubRuleTwoFive}{\noalign{\kern-1pt
    {\color{DualverseC}\hrule height\dimexpr2pt+\cmidrulewidth\relax}%
    \kern\dimexpr-1pt-\cmidrulewidth\relax}%
    \omit{\color{DualverseC}\leaders\hrule height\cmidrulewidth\hfill}%
    &\DVGroupLine{5}&\DVGroupLine{5}\cr
    \noalign{{\color{DualverseC}\hrule height 2.5pt}}}
  \newcommand{\DVSubRuleTwoFour}{\noalign{\kern-1pt
    {\color{DualverseC}\hrule height\dimexpr2pt+\cmidrulewidth\relax}%
    \kern\dimexpr-1pt-\cmidrulewidth\relax}%
    \omit{\color{DualverseC}\leaders\hrule height\cmidrulewidth\hfill}%
    &\DVGroupLine{4}&\DVGroupLine{4}\cr
    \noalign{{\color{DualverseC}\hrule height 2.5pt}}}
  \newcommand{\DVSubRuleThreeThree}{\noalign{\kern-1pt
    {\color{DualverseC}\hrule height\dimexpr2pt+\cmidrulewidth\relax}%
    \kern\dimexpr-1pt-\cmidrulewidth\relax}%
    \omit{\color{DualverseC}\leaders\hrule height\cmidrulewidth\hfill}%
    &\DVGroupLine{3}&\DVGroupLine{3}&\DVGroupLine{3}\cr
    \noalign{{\color{DualverseC}\hrule height 2.5pt}}}
  \makeatother
\else
  \newcommand{\DualverseCaptionTitle}[1]{\textbf{#1}}
  \newcommand{\DVHeaderRow}{\toprule}
  \newcommand{\DVHead}[2]{\multicolumn{1}{#1}{\textbf{#2}}}
  \newcommand{\DVHeadSpan}[2]{\multicolumn{#1}{c}{\textbf{#2}}}
  \newcommand{\DVFirstRow}[1]{\midrule #1}
  \newcommand{\DVLastRow}[1]{#1}
  \newcommand{\DVBottomRule}{\bottomrule}
  \newcommand{\DVGroup}[2]{\multicolumn{#1}{l}{\textbf{#2}}}
  \newcommand{\DVSubRuleTwoFive}{\cmidrule(lr){2-6}\cmidrule(lr){7-11}}
  \newcommand{\DVSubRuleTwoFour}{\cmidrule(lr){2-5}\cmidrule(lr){6-9}}
  \newcommand{\DVSubRuleThreeThree}{\cmidrule(lr){2-4}\cmidrule(lr){5-7}\cmidrule(lr){8-10}}
\fi

\definecolor{oursblue}{HTML}{2A78D6}
\definecolor{steorange}{HTML}{EB6834}
\definecolor{ink}{HTML}{1F2328}
\definecolor{muted}{HTML}{5B616A}
\definecolor{tablefill}{HTML}{E4EEFB}
\definecolor{sitefill}{HTML}{F3F4F6}
\definecolor{ruleblue}{HTML}{113256}

\newtheorem{proposition}{Proposition}

\newcommand{\R}{\mathbb{R}}
\newcommand{\E}{\mathbb{E}}

\newcommand{\clip}{\operatorname{clip}}

\newcounter{wmalg}
\newcounter{wmalgline}
\crefname{wmalg}{Algorithm}{Algorithms}
\Crefname{wmalg}{Algorithm}{Algorithms}
\newcommand{\WMAlgLine}{\stepcounter{wmalgline}{\scriptsize\color{muted}\thewmalgline:}}
\newdimen\WMAlgIndent \WMAlgIndent=1.25em
\newcommand\WMAlgInd[1]{\leftskip=#1\WMAlgIndent\relax}
\newenvironment{wmalgorithm}[2]{
  \setcounter{wmalgline}{0}%
  \par\small\noindent
  {\color{ruleblue}\hrule height 0.9pt}%
  \refstepcounter{wmalg}\label{#1}%
  \nointerlineskip\vbox to 20pt{\vfil
    \hbox{\ifpreprint\small\DualverseHeadingFont\else\small\bfseries\fi\color{ink}Algorithm~\thewmalg:\;#2}%
    \vfil}%
  {\color{ruleblue}\hrule height 0.45pt}\vskip 3pt
  \setlength\extrarowheight{0pt}%
  \noindent\tabularx{\linewidth}{@{}r@{\hspace{0.75em}}>{\raggedright\arraybackslash
      \hangafter=1 \hangindent=1.5em}X@{}}}
 {\endtabularx\par\vskip 3pt{\color{ruleblue}\hrule height 0.9pt}}

\title{Training Deep Networks as Teams of Reinforcement Learning Agents}

\ifpreprint
  \input{authors}
\else
  \author{%
    Anonymous Author(s) \\
    Affiliation \\
    Address \\
    \texttt{email} \\
  }
\fi

\begin{document}
\ifpreprint\raggedbottom\fi
\typeout{FORMAT-LINEWIDTH=\the\linewidth}

\ifpreprint
  \input{sections/abstract}
  \maketitle
  \begingroup
    \makeatletter\def\@makefnmark{}\makeatother
    \renewcommand\thefootnote{}%
    \footnotetext[0]{This work extends a human-verified finding made by an \href{https://rstation.ai/}{rStation} agent as part of our \href{https://dualverse.ai/auto_research}{Autonomous Research Program}. See \cref{sec:ai-use} for a discussion of AI use.}%
  \endgroup
  \vspace{1.2ex}
\else
  \maketitle
  \input{sections/abstract}
\fi

\input{sections/introduction}
\input{sections/background}
\input{sections/method}
\input{sections/experiments}
\input{sections/related_work}
\input{sections/conclusion}
\ifpreprint
  \input{sections/ai_use}
\fi

\clearpage
\bibliographystyle{unsrtnat}
\bibliography{references}

\ifpreprint\else
  \clearpage
  \input{sections/checklist}
\fi

\clearpage
\appendix
\renewcommand{\thetable}{A\arabic{table}}
\renewcommand{\thefigure}{A\arabic{figure}}
\renewcommand{\theHtable}{A\arabic{table}}
\renewcommand{\theHfigure}{A\arabic{figure}}
\setcounter{table}{0}
\setcounter{figure}{0}
\input{sections/appendix}

\end{document}

%% file: authors.tex
\SetPaperCode{https://github.com/dualverse-ai/adaptive-noise-control}
\SetPaperDate{24-Dec-2026}
\SetCorrespondence{info@dualverse.ai}
\SetPaperLogo{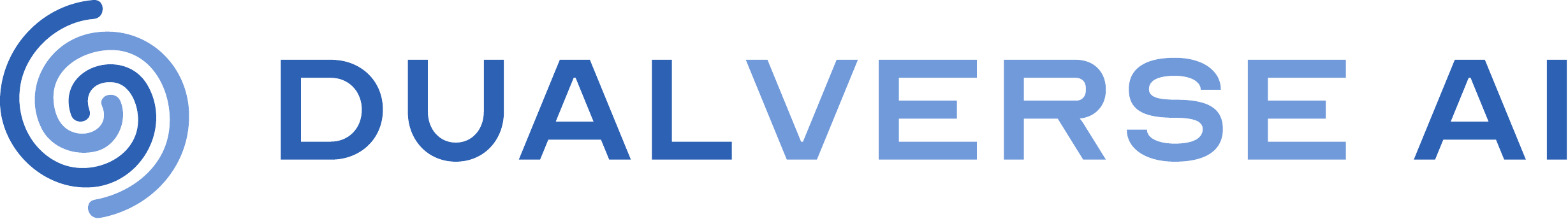}
\SetPDFAuthor{Stephen Chung, Wenyu Du}
\SetHeaderTitle{Training Deep Networks as Teams of Reinforcement Learning Agents}
\SetDualverseAuthors{%
  Stephen Chung\\DualverseAI%
  \and Wenyu Du\\DualverseAI%
}{%
  {\sffamily\bfseries\color{DualverseA}%
    Stephen Chung \quad\quad Wenyu Du%
  }\\[1em]
  \parbox{0.9\linewidth}{\centering
    \normalfont\sffamily\bfseries\small\color{DualverseB}%
    DualverseAI%
  }%
}

%% file: sections/abstract.tex
\begin{abstract}
Backpropagation powers modern deep learning, yet it requires a separate backward pass through differentiable activations, leaving biologically motivated rules behind at scale.
Prior work introduced Weight Maximization (WM), a local, backward-phase-free alternative that treats each stochastic binary neuron as a reinforcement-learning (RL) agent rewarded for increasing its outgoing weights.
However, it has been shown to work only with two hidden layers on toy RL tasks, and suffers from stability issues when scaling to deeper networks.
We propose \textbf{Adaptive Noise Control (ANC)}, a local mechanism that stabilizes WM for deep networks by regulating the output variance of each neuron, preventing variance from compounding across layers.
Our experiments show that, applied to an eight-layer neural network, WM with ANC reaches $100.8\%$ of backpropagation's return on MinAtar and $97.4\%$ across five raw-pixel Atari games, significantly improving upon vanilla WM.
We further evaluate WM with ANC on three supervised learning tasks, showing that it reaches $99.4\%$ of the performance of backpropagation in deep networks.
These results suggest that the general idea of neuron-as-agent can scale to train deep neural networks with proper local rewards and stabilizing mechanisms while remaining free of a backward phase.
\end{abstract}

%% file: sections/introduction.tex
\section{Introduction}
\label{sec:intro}

Backpropagation~\citep{rumelhart1986learning,lecun2015deep} is the standard algorithm for training deep neural networks, yet it relies on a separate backward pass that sends exact error derivatives through differentiable activations~\citep{lillicrap2020backpropagation}.
Existing biologically motivated alternatives generally either remain confined to shallow networks and simpler benchmarks~\citep{lillicrap2016random,bartunov2018assessing,dellaferrera2022error,laborieux2022holomorphic,journe2023hebbian,guan2024temporal,wu2026local}, or scale to greater depth only with inferior accuracy to backpropagation, restricted architectures, or iterative inference~\citep{nokland2016direct,launay2020direct,hinton2022forward,sun2025deeperforward,pinchetti2025benchmarking,innocenti2025mupc}.
Scaling a single, backward-phase-free rule to deep networks that rival backpropagation across both reinforcement learning (RL) and supervised learning therefore remains an open challenge.

Another line of work alternative to backpropagation is the coagent network~\citep{barto1985learning,thomas2011policy,kostas2020asynchronous,chung2021map}, where each neuron is treated as an RL agent: each neuron is a stochastic unit (typically binary) trained by REINFORCE~\citep{williams1992simple} using the same environment reward.
This remains backward-phase-free, but suffers from inefficient credit assignment~\citep{chung2022faster}.
To improve credit assignment, Weight Maximization (WM)~\citep{chung2022learning} instead rewards each neuron for increasing the norm of its outgoing weights rather than the environment reward.
The motivation is that the norm of a neuron's outgoing weights approximates how useful it is to the network, and maximizing it has been shown to give a first-order approximation of the true gradient~\citep{chung2023unbiased}.
Unlike backpropagation, WM requires only local signals relayed through changes in outgoing weights, without a separate backward phase.
Yet WM has previously worked only in networks with two hidden layers on toy RL tasks~\citep{chung2022learning}.
We therefore ask whether WM can train deep networks on competitive RL and supervised learning benchmarks while keeping its local, backward-phase-free design.

\begin{figure}[t]
\centering
\includegraphics[width=\linewidth]{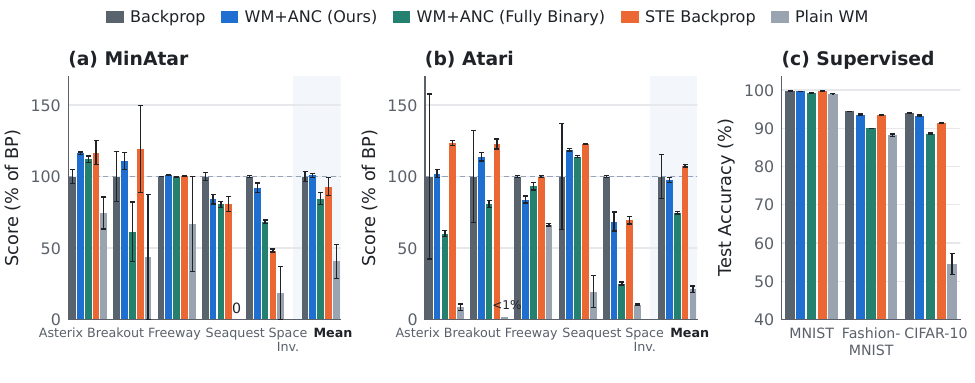}
\caption{\DualverseCaptionTitle{Summary of depth-eight performance across RL and supervised learning.} Backprop uses continuous activations, whereas WM+ANC, WM+ANC (Fully Binary), STE Backprop, and Plain WM use binary hidden activations. (a)~MinAtar five-game return at 200M frames normalized to Backprop. (b)~Raw-pixel Atari five-game return at 200M frames normalized to Backprop. (c)~Test accuracy on three supervised learning tasks. Error bars show $\pm 1$ SE across three seeds.}
\label{fig:headline}
\end{figure}

We scale WM to deep networks by resolving the instability that blocks depth scaling (\cref{fig:method}).
In a deep network of stochastic binary neurons, the variance of each neuron compounds across depth, leading to unstable network outputs, whereas lowering noise naively weakens exploration.
We address this with \textbf{Adaptive Noise Control (ANC)}: normalizing each neuron's preactivation and regulating its temperature so that its output variance anneals from high to low throughout training, enabling both early exploration and stable final performance.
After stabilization, the resulting network can be trained with standard AdamW~\citep{loshchilov2019decoupled}, without tuning separate learning rates across hidden layers as required in the original WM paper.

We evaluate WM with ANC on RL tasks, MinAtar~\citep{young2019minatar} and raw-pixel Atari~\citep{bellemare2013arcade}, using an eight-layer neural network, comparing against backpropagation, STE Backprop~\citep{bengio2013estimating,hubara2016binarized}, and Plain WM (\cref{fig:headline}). Of these methods, backpropagation uses a conventional continuous-activation network, whereas the others use binary-activation networks.
Across the five MinAtar games, WM with ANC reaches $100.8\%$ of backpropagation's return, outperforming Plain WM ($40.6\%$) and beating STE Backprop ($93.0\%$).
Across five raw-pixel Atari games, it achieves $97.4\%$ of backpropagation's return, outperforming Plain WM ($21.0\%$) and remaining close to STE Backprop ($107.6\%$).

We further evaluate WM with ANC by training an eight-layer neural network on supervised learning tasks. WM with ANC scores $99.6\%$ accuracy on MNIST~\citep{lecun1998gradient}, $93.6\%$ on Fashion-MNIST~\citep{xiao2017fashion}, and $93.3\%$ on CIFAR-10~\citep{krizhevsky2009learning}, reaching $99.4\%$ of backpropagation's accuracy on average, slightly ahead of STE Backprop and outperforming Plain WM. WM with ANC also scales with network depth: on CIFAR-10, it scales up to 32 hidden layers while retaining its performance ($92.6\%$), whereas Plain WM collapses. Finally, we extend WM with ANC to train fully binary neural networks, where both activations and hidden weights are binary, showing that it retains $84.4\%$ of backpropagation's performance on MinAtar ($94.2\%$ on CIFAR-10) while enabling $3.5\times$ to $15.2\times$ faster inference on CPUs. These results suggest WM with ANC's potential for training inference-efficient neural networks.

Our main contributions are as follows:
\begin{itemize}[leftmargin=1.4em,itemsep=1pt,topsep=2pt]
\item \textbf{Scaling Weight Maximization.} We propose Adaptive Noise Control to stabilize WM and allow scaling across layers while remaining backward-phase-free, showing the feasibility of coagent networks for training deep networks.
\item \textbf{Evaluation on both RL and supervised learning tasks.} In contrast to previous work on coagent networks, which is mostly evaluated only on RL tasks, we show that WM with ANC can be applied to both RL and supervised learning tasks with performance competitive with backpropagation.
\item \textbf{Binary extensions.} Our experiments show that WM with ANC can train fully binary neural networks that offer significant inference speedups and memory savings at the cost of a modest performance drop.
\end{itemize}

%% file: sections/background.tex
\section{Background: Weight Maximization}
\label{sec:bg-wm}

In this work, we mainly consider feedforward neural networks of stochastic binary neurons.
A network has $D$ hidden layers, indexed by $l = 1, \dots, D$, followed by a linear output layer $D + 1$.
Instead of applying a deterministic activation function, each hidden neuron outputs a randomly sampled binary value whose probability depends on its preactivation.
Concretely, let $\mathbf{x}_l \in \R^n$ denote the input vector entering layer $l$ (where $n$ is the layer's input dimension), and let $W_l$ be the weight matrix of layer $l$.
For neuron $i$ in layer $l$, we denote its weight vector (the corresponding row of $W_l$) by $\mathbf{w}_i$, its scalar bias by $b_i$, its preactivation by $z_i = \mathbf{w}_i^\top \mathbf{x}_l + b_i$, and its outgoing weight vector (the corresponding column of $W_{l+1}$) by $\mathbf{u}_i$.
During the forward pass, for each hidden layer $l = 1, \dots, D$, neuron $i$ samples a binary output $h_i \in \{-1, +1\}$ (or $\{0, 1\}$) from a Bernoulli distribution parameterized by $z_i$, such as a Bernoulli-sigmoid unit where $P(h_i = +1 \mid z_i) = \mathrm{sigmoid}(z_i)$ and $\mathrm{sigmoid}(a) = 1 / (1 + e^{-a})$.

\paragraph{Weight Maximization.}
Weight Maximization (WM)~\citep{chung2022learning} is an alternative to backpropagation that treats each hidden neuron as an RL agent rewarded for increasing the squared norm of its outgoing weights.
Intuitively, this norm reflects how much the layer above relies on the neuron: if a neuron produces a helpful feature, the layer above tends to learn larger weights on its output, whereas if it emits mostly noise, those weights tend to shrink toward zero.
\citet{chung2022learning,chung2023unbiased} also shows that maximizing this proxy gives a first-order approximation of the true objective gradient.

To be specific, in WM, the output layer $D + 1$ is trained with the standard objective gradient $\nabla J$, where $J$ is the scalar objective to maximize (expected return in RL, or negative cross-entropy loss in supervised learning), while each hidden layer is trained with REINFORCE~\citep{williams1992simple}.
After layer $l + 1$ updates its weights so that neuron $i$'s outgoing weights change by $\Delta \mathbf{u}_i$, the change in squared norm is
\begin{equation}
\|\mathbf{u}_i + \Delta \mathbf{u}_i\|_2^2 - \|\mathbf{u}_i\|_2^2 = 2 \mathbf{u}_i^\top \Delta \mathbf{u}_i + \|\Delta \mathbf{u}_i\|_2^2.
\label{eq:wm-norm}
\end{equation}
Dropping this second-order term and the constant factor of $2$, WM defines the local reward of neuron $i$ in layer $l$ as
\begin{equation}
r_i = \mathbf{u}_i^\top \Delta \mathbf{u}_i.
\label{eq:wm-reward}
\end{equation}
Given this local reward, hidden neuron $i$ updates its weights using REINFORCE:
\begin{equation}
\Delta \mathbf{w}_i = \eta\,(r_i - \beta_i)\,g_i\,\mathbf{x}_l, \qquad g_i = \frac{\partial \log P(h_i \mid z_i)}{\partial z_i},
\label{eq:wm-reinforce}
\end{equation}
where $\eta > 0$ is the step size, $\beta_i$ is a scalar reward baseline, $z_i$ is the preactivation of neuron $i$ in layer~$l$, and $g_i$ is its score function.

\paragraph{Updates without a backward phase.}
Unlike backpropagation, there is no separate backward phase in WM.
In~\eqref{eq:wm-reward} and~\eqref{eq:wm-reinforce}, updating neuron $i$ in layer $l$ relies only on local quantities.
As a result, WM visits layers from $l = 1$ to $D + 1$ and updates each layer during the forward pass using the outgoing weight change produced by layer $l + 1$ on the previous step.
Because each of the $D + 1 - l$ layers above layer $l$ takes one step to compute its update and pass its weight change downward, the reward for an output $h_i$ chosen at step $t$ lags behind by $D + 1 - l$ steps, arriving in $\Delta \mathbf{u}_i$ at step $t + D + 1 - l$~\citep{chung2022learning}.
To handle this delay, layer $l$ keeps a small local buffer of its inputs and scores from the last $D + 1 - l$ steps.
When $\Delta \mathbf{u}_i$ arrives from layer $l + 1$, layer~$l$ pairs it with the buffered entry from $D + 1 - l$ steps earlier to update its weights via~\eqref{eq:wm-reward} and~\eqref{eq:wm-reinforce}.
It then runs its forward pass on the new input and records the new values in the buffer.
This removes the separate backward phase without storing copies of past weights.
See \citet{chung2022learning} for a discussion of the biological plausibility of this update schedule.

%% file: sections/method.tex
\section{Adaptive Noise Control}
\label{sec:method}

\begin{figure}[t]
\centering
\includegraphics[width=\linewidth]{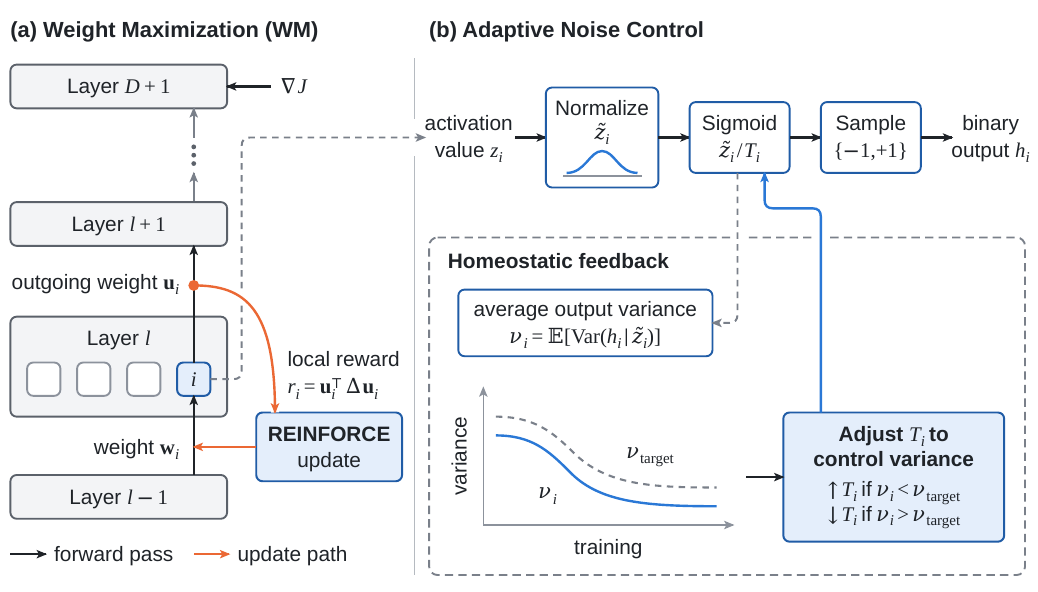}
\caption{\DualverseCaptionTitle{Overview of Weight Maximization (WM) and Adaptive Noise Control (ANC).} (a)~In WM, each hidden neuron updates its weights with REINFORCE using a local reward from changes in its outgoing weights, without a separate backward phase; the output layer uses the objective gradient. (b)~Adaptive Noise Control normalizes each neuron's preactivation and adjusts its temperature $T_i$ so its output variance anneals from high to low during training.}
\label{fig:method}
\end{figure}

The original WM works well with two hidden layers, but fails to scale to deeper networks because neuron output variance compounds across depth and unnormalized preactivations saturate.
We resolve these instabilities with \textbf{Adaptive Noise Control (ANC)} while keeping WM's backward-free and local properties (\cref{fig:method}).

\subsection{Regulating Neuron Output Variance}
\label{sec:noise-control}

In a deep network of stochastic neurons, the variance of neurons compounds across layers and makes the final network output unstable.
Conversely, setting a small fixed temperature for each neuron avoids unstable outputs, but weakens the exploration needed for neurons to learn.
Adaptive Noise Control resolves this trade-off in three steps.

\paragraph{Preactivation normalization.}
To stabilize learning, we first normalize the weighted sum $z_i = \mathbf{w}_i^\top \mathbf{x}_l$ so that it has zero mean and unit variance before adding the learned bias $b_i$:
\begin{equation}
\tilde{z}_i = \frac{z_i - \mu_i}{\tau_i} + b_i.
\label{eq:preact-norm}
\end{equation}
Here $\mu_i$ and $\tau_i^2$ are the mean and variance of $z_i$ (so $\tau_i > 0$ is the standard deviation).
Without this step, growing weights push $z_i$ far from zero, saturating the neuron so it becomes almost deterministic and loses learning signal.
In RL, $\mu_i$ and $\tau_i^2$ are running averages updated after each rollout.
In supervised learning, we compute them from the current batch during training (as in standard batch normalization~\citep{ioffe2015batch}) and use running statistics at evaluation.

\paragraph{Neuron output.}
Original WM uses Bernoulli-sigmoid units with $h_i \in \{0, 1\}$ and $P(h_i = 1 \mid z_i) = \mathrm{sigmoid}(z_i)$.
We make two changes: bipolar outputs $h_i \in \{-1, +1\}$ (which eliminate the second-order gradient bias present in unipolar $\{0, 1\}$ units; see \cref{app:theory}) and a per-neuron temperature $T_i > 0$ adapted as described next:
\begin{equation}
p_i = P(h_i = +1 \mid \tilde{z}_i) = \mathrm{sigmoid}\!\left(\frac{\tilde{z}_i}{T_i}\right), \qquad h_i \in \{-1, +1\}.
\label{eq:neuron-out}
\end{equation}
Its score function with respect to $\tilde{z}_i$ takes the bounded closed form
\begin{equation}
g_i = \frac{\partial \log P(h_i \mid \tilde{z}_i)}{\partial \tilde{z}_i} = \frac{\mathbf{1}[h_i = +1] - p_i}{T_i}.
\label{eq:logistic-score}
\end{equation}

\paragraph{Adapting the temperature.}
To control the variance of neuron outputs, each neuron tracks its average output variance to decide whether to increase or decrease its temperature $T_i$.
Concretely, noting that the conditional output variance is $\mathrm{Var}(h_i \mid \tilde{z}_i) = 4\,p_i(1 - p_i)$, we estimate the average output variance by a running average of $4\,p_i(1 - p_i)$ across rollouts in RL (or a batch average in supervised learning), denoted by $\nu_i$, and adjust $T_i$ multiplicatively toward a target $\nu_{\mathrm{target}}$:
\begin{equation}
T_i \leftarrow \clip\!\left[
  T_i \exp\!\left(
    \kappa\,\clip\!\left(\log \frac{\nu_{\mathrm{target}} + \epsilon_\nu}{\nu_i + \epsilon_\nu},\,-1,\,1\right)
  \right),\,T_{\min},\,T_{\max}
\right].
\label{eq:homeo}
\end{equation}
Here $\kappa > 0$ sets the adaptation rate, a small constant $\epsilon_\nu > 0$ avoids division by zero, and $[T_{\min}, T_{\max}]$ keeps $T_i$ bounded.
When $\nu_i$ falls below $\nu_{\mathrm{target}}$, $T_i$ grows to restore exploration; when $\nu_i$ rises above $\nu_{\mathrm{target}}$, $T_i$ shrinks to curb noise.
The target $\nu_{\mathrm{target}}$ holds at $\nu_{\mathrm{start}}$ early in training, anneals linearly down to a small nonzero value $\nu_{\mathrm{end}}$, and stays at $\nu_{\mathrm{end}}$ near the end.
This mirrors homeostatic plasticity~\citep{turrigiano2004homeostatic,triesch2005gradient}, where neurons regulate their own excitability to keep firing activity near a target.

\paragraph{Deterministic inference.}
At evaluation time, we take the zero-temperature limit ($T_i \to 0$).
From~\eqref{eq:preact-norm}, the normalization statistics and bias fold into a single scalar threshold $\theta_i = \mu_i - b_i\,\tau_i$, so the neuron computes $h_i = \mathrm{sign}(z_i - \theta_i)$ with no divisions or noise.

\paragraph{Training.}
Original WM tuned per-layer learning rates, making it hard to scale to deeper networks.
In this work, we tune only the first (non-convolutional) layer and output layer learning rates while keeping all middle hidden layers at a single shared learning rate.
Moreover, we use AdamW~\citep{loshchilov2019decoupled} instead of Adam~\citep{kingma2015adam} as the optimizer.
We compute local rewards $r_i = \mathbf{u}_i^\top \Delta \mathbf{u}_i$ from the raw pre-AdamW outgoing updates and pass each neuron's normalized batch gradient estimate
\begin{equation}
\hat{\mathbf{g}}_i = \frac{1}{B\,\tau_i} \sum_{s=1}^B r_i^{(s)}\,g_i^{(s)}\,\mathbf{x}_l^{(s)}
\label{eq:batch-grad}
\end{equation}
directly to AdamW.
\cref{alg:anc} summarizes the complete algorithm.

\begin{figure}[t]
\begin{wmalgorithm}{alg:anc}{Weight Maximization with Adaptive Noise Control}
\multicolumn{2}{@{}l}{\textbf{Require:} Batch size $B$, target variance schedule $\nu_{\mathrm{target}}$} \\[2pt]
\WMAlgLine & Initialize weights $\{W_l, \mathbf{b}_l\}_{l=1}^{D+1}$ and temperatures $\{T_i\}$ \\
\WMAlgLine & \textbf{for} each training batch \textbf{do} \\
\WMAlgLine & \WMAlgInd1 \textbf{for} layer $l = 1, \dots, D$ \textbf{do}\hfill{\footnotesize\color{muted}$\triangleright$ forward pass and local updates} \\
\WMAlgLine & \WMAlgInd2 Normalize $\tilde{z}_i$ via~\eqref{eq:preact-norm}, sample $h_i$ via~\eqref{eq:neuron-out}, compute score $g_i$ via~\eqref{eq:logistic-score}, and buffer $(\mathbf{x}_l, g_i)$ \\
\WMAlgLine & \WMAlgInd2 \textbf{if} pending update $\Delta \mathbf{u}_i$ from layer $l + 1$ is available \textbf{then} \\
\WMAlgLine & \WMAlgInd3 Compute local rewards $r_i = \mathbf{u}_i^\top \Delta \mathbf{u}_i$ via~\eqref{eq:wm-reward} \\
\WMAlgLine & \WMAlgInd3 Compute $\hat{\mathbf{g}}_i$ via~\eqref{eq:batch-grad} using buffered $(\mathbf{x}_l, g_i)$ and pass raw updates to layer $l - 1$ (if $l > 1$) \\
\WMAlgLine & \WMAlgInd3 Update $(W_l, \mathbf{b}_l)$ with AdamW using $\hat{\mathbf{g}}_i$ \\
\WMAlgLine & \WMAlgInd1 Evaluate output layer $D + 1$, pass raw updates to layer $D$, and update $(W_{D+1}, \mathbf{b}_{D+1})$ with AdamW \\
\WMAlgLine & \WMAlgInd1 Update temperatures $\{T_i\}$ toward $\nu_{\mathrm{target}}$ via~\eqref{eq:homeo} \\
\end{wmalgorithm}
\end{figure}

\subsection{Extension to Fully Binary Neural Networks}
\label{sec:binary-weights}

We further extend WM with ANC to train fully binary neural networks, where both weights and activations take binary values rather than only activations.
Binary weights and activations reduce model storage and significantly speed up inference by replacing floating-point multiplications with cheap binary operations.
Following XNOR-Net~\citep{rastegari2016xnor}, each neuron $i$ in hidden-to-hidden layers ($l = 2, \dots, D$) maintains a full-precision latent weight vector $\mathbf{w}_i$ during training and binarizes it as
\begin{equation}
\hat{\mathbf{w}}_i = c_i\,\mathrm{sign}(\mathbf{w}_i), \qquad c_i = \frac{1}{n}\|\mathbf{w}_i\|_1,
\label{eq:bin-weight}
\end{equation}
where $n$ is the dimension of $\mathbf{w}_i$ and $c_i > 0$ is the mean absolute value of its entries.
The first layer and the output layer remain in full precision.

Training follows the same algorithm with two changes: $\hat{\mathbf{w}}_i$ replaces $\mathbf{w}_i$ in the forward pass ($z_i = \hat{\mathbf{w}}_i^\top \mathbf{x}_l$) and local reward ($r_i = \hat{\mathbf{u}}_i^\top \Delta \mathbf{u}_i$), while the batch gradient $\hat{\mathbf{g}}_i$ in~\eqref{eq:batch-grad} is computed with respect to $\hat{\mathbf{w}}_i$ and applied directly to the latent weight $\mathbf{w}_i$ (with no gradient through $\mathrm{sign}(\mathbf{w}_i)$ or $c_i$).
At inference, we discard the latent weights and keep only the binary weight signs and per-neuron scales.

%% file: sections/experiments.tex
\section{Experiments}
\label{sec:experiments}

We evaluate Weight Maximization with Adaptive Noise Control (WM+ANC) across deep RL and supervised learning, testing whether it can match backpropagation in eight-layer networks, scale to greater width and depth, and extend to fully binary weights.

\subsection{Experimental Setup}
\label{sec:setup}

\paragraph{Benchmarks and architectures.}
We evaluate all methods on three benchmark suites using deep networks with $D = 8$ hidden layers.
\begin{itemize}[leftmargin=1.4em,itemsep=2pt,topsep=2pt]
\item \textbf{MinAtar}~\citep{young2019minatar}: All five games (Asterix, Breakout, Freeway, Seaquest, and Space Invaders) trained for 200M frames with PPO~\citep{schulman2017proximal}. The network has two convolutional hidden layers followed by six dense residual~\citep{he2016deep} hidden layers of width 2,048 and a linear policy and value head.
\item \textbf{Atari 200M}~\citep{bellemare2013arcade}: Five games from raw $84 \times 84$ stacked grayscale frames (Asterix, Breakout, Freeway, Seaquest, and Space Invaders) trained for 200M frames with PPO. The network has three convolutional hidden layers followed by five dense residual hidden layers of width 2,048.
\item \textbf{Supervised learning}: Image classification on MNIST~\citep{lecun1998gradient}, Fashion-MNIST~\citep{xiao2017fashion}, and CIFAR-10~\citep{krizhevsky2009learning} using an eight-layer convolutional network with residual connections, followed by global average pooling~\citep{lin2014network} and a linear classification head. On each dataset, we also evaluate a plain eight-layer network with all residual skip connections removed.
\end{itemize}
Convolutional hidden layers follow the same local rule as dense layers: each spatial location and output channel acts as a stochastic binary neuron, and local updates sum across spatial positions for shared convolutional weights.

\paragraph{Methods compared.}
We compare five methods: \textbf{Backprop (BP)} trains the network with standard backpropagation; \textbf{STE Backprop} trains a binary-activation network using straight-through estimator backpropagation~\citep{bengio2013estimating,hubara2016binarized}; \textbf{Plain WM} is the original Weight Maximization algorithm~\citep{chung2022learning} with Bernoulli-sigmoid units, without ANC; \textbf{WM+ANC} is WM paired with our Adaptive Noise Control from \cref{sec:method}; and \textbf{WM+ANC (Fully Binary)} extends WM with ANC to binary hidden weights (\cref{sec:binary-weights}). All methods share identical architectures and train with standard AdamW~\citep{loshchilov2019decoupled} (with zero weight decay for Plain WM), with Backprop using continuous ReLU activations and the remaining four using binary hidden activations.

\paragraph{Tuning and evaluation protocol.}
In RL, each method's main hyperparameter is tuned on Breakout, then transferred unchanged to all remaining games.
On raw-pixel Atari, analogous to standard advantage normalization in RL, we additionally normalize per-layer local rewards by their layerwise RMS and apply dual-clip PPO~\citep{ye2020mastering}.
In supervised learning, hyperparameters are chosen on a held-out validation split and evaluated once on the test set.
Unless stated otherwise, we report deterministic-hidden evaluation ($T_i \to 0$) as mean $\pm$ standard error across three seeds.
Further training and evaluation details can be found in \cref{app:details}.

\subsection{Main Results}
\label{sec:main-results}

\begin{table}[t]
\centering
\caption{\DualverseCaptionTitle{MinAtar final return at 200M frames.} Mean $\pm$ SE over three seeds (128 evaluation episodes per seed). Mean (\% of BP) averages scores normalized to each game's BP mean (treated as a fixed reference), combining per-game standard errors across the five games.}
\label{tab:main}
\small
\setlength{\tabcolsep}{4.8pt}
\begin{tabular}{l r@{\,}l r@{\,}l r@{\,}l r@{\,}l r@{\,}l}
\DVHeaderRow
\DVHead{l}{Game} & \DVHeadSpan{2}{Backprop} & \DVHeadSpan{2}{\shortstack{WM+ANC\\(Ours)}} & \DVHeadSpan{2}{\shortstack{WM+ANC\\(Fully Binary)}} & \DVHeadSpan{2}{\shortstack{STE\\Backprop}} & \DVHeadSpan{2}{Plain WM} \\
\DVFirstRow{Asterix        & $56.2$     & {\scriptsize$\pm\,2.8$}   & $65.3$      & {\scriptsize$\pm\,0.5$}   & $63.0$      & {\scriptsize$\pm\,1.2$}   & $65.6$      & {\scriptsize$\pm\,4.7$}   & $41.8$    & {\scriptsize$\pm\,6.3$}} \\
Breakout       & $926.4$    & {\scriptsize$\pm\,162.5$} & $1{,}026.7$ & {\scriptsize$\pm\,55.0$}  & $567.1$     & {\scriptsize$\pm\,193.4$} & $1{,}104.5$ & {\scriptsize$\pm\,281.4$} & $404.1$   & {\scriptsize$\pm\,404.1$} \\
Freeway        & $67.7$     & {\scriptsize$\pm\,0.1$}   & $68.4$      & {\scriptsize$\pm\,0.1$}   & $67.6$      & {\scriptsize$\pm\,0.2$}   & $67.8$      & {\scriptsize$\pm\,0.2$}   & $45.1$    & {\scriptsize$\pm\,22.6$} \\
Seaquest       & $173.7$    & {\scriptsize$\pm\,4.7$}   & $146.0$     & {\scriptsize$\pm\,5.7$}   & $139.9$     & {\scriptsize$\pm\,3.5$}   & $140.4$     & {\scriptsize$\pm\,8.9$}   & $0.0$     & {\scriptsize$\pm\,0.0$} \\
Space Invaders & $3{,}613.9$& {\scriptsize$\pm\,29.7$}  & $3{,}332.2$ & {\scriptsize$\pm\,113.9$} & $2{,}462.9$ & {\scriptsize$\pm\,45.4$}  & $1{,}742.5$ & {\scriptsize$\pm\,38.9$}  & $668.8$   & {\scriptsize$\pm\,668.8$} \\
\midrule
\DVLastRow{\textbf{Mean (\% of BP)} & $100.0$ & {\scriptsize$\pm\,3.7$} & $100.8$ & {\scriptsize$\pm\,1.5$} & $84.4$ & {\scriptsize$\pm\,4.2$} & $93.0$ & {\scriptsize$\pm\,6.4$} & $40.6$ & {\scriptsize$\pm\,11.8$}} \\
\DVBottomRule
\end{tabular}
\end{table}

\begin{figure}[t]
\centering
\includegraphics[width=\linewidth]{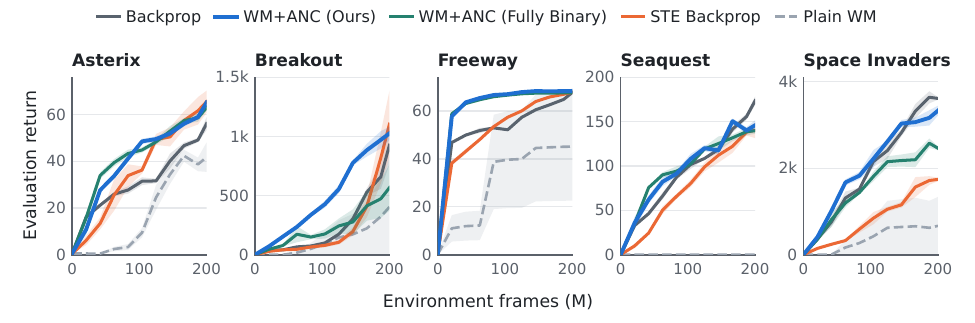}
\caption{\DualverseCaptionTitle{MinAtar learning curves over 200M frames.} Evaluation return (mean $\pm$ SE across three seeds) for all five games.}
\label{fig:minatar-curves}
\end{figure}

\paragraph{MinAtar.}
\cref{fig:headline}a and \cref{tab:main} report MinAtar performance across all five games, while \cref{fig:minatar-curves} plots the learning curve on each game. WM with ANC averages $100.8\% \pm 1.5\%$ of BP, outperforming BP on Asterix, Breakout, and Freeway while remaining close on Seaquest and Space Invaders with low cross-seed variance. It beats STE Backprop ($93.0\% \pm 6.4\%$) on five-game average (including nearly $2\times$ STE Backprop's return on Space Invaders) and strongly outperforms Plain WM ($40.6\% \pm 11.8\%$) on all five games. Plain WM is unstable with eight layers: it collapses to zero on all three Seaquest seeds, as well as on two of three seeds for both Breakout and Space Invaders, confirming that ANC is necessary for reliable deep training.

\begin{table}[t]
\centering
\caption{\DualverseCaptionTitle{Raw-pixel Atari final return at 200M frames.} Mean $\pm$ SE over three seeds (32 evaluation episodes per seed). Mean (\% of BP) averages scores normalized to each game's BP mean (treated as a fixed reference), combining per-game standard errors across the five games.}
\label{tab:atari}
\small
\setlength{\tabcolsep}{4.5pt}
\begin{tabular}{l r@{\,}l r@{\,}l r@{\,}l r@{\,}l r@{\,}l}
\DVHeaderRow
\DVHead{l}{Game} & \DVHeadSpan{2}{Backprop} & \DVHeadSpan{2}{\shortstack{WM+ANC\\(Ours)}} & \DVHeadSpan{2}{\shortstack{WM+ANC\\(Fully Binary)}} & \DVHeadSpan{2}{\shortstack{STE\\Backprop}} & \DVHeadSpan{2}{Plain WM} \\
\DVFirstRow{Asterix        & $5{,}104.2$ & {\scriptsize$\pm\,2{,}949.1$} & $5{,}206.2$ & {\scriptsize$\pm\,145.8$} & $3{,}068.2$ & {\scriptsize$\pm\,114.3$} & $6{,}301.6$ & {\scriptsize$\pm\,89.9$}  & $433.9$ & {\scriptsize$\pm\,115.2$}} \\
Breakout       & $290.8$     & {\scriptsize$\pm\,93.9$}      & $331.2$     & {\scriptsize$\pm\,8.7$}   & $234.9$     & {\scriptsize$\pm\,7.2$}   & $356.9$     & {\scriptsize$\pm\,10.2$}  & $1.3$   & {\scriptsize$\pm\,0.1$} \\
Freeway        & $33.0$      & {\scriptsize$\pm\,0.3$}       & $27.7$      & {\scriptsize$\pm\,0.8$}   & $30.7$      & {\scriptsize$\pm\,0.9$}   & $33.0$      & {\scriptsize$\pm\,0.3$}   & $21.9$  & {\scriptsize$\pm\,0.3$} \\
Seaquest       & $1{,}502.3$ & {\scriptsize$\pm\,554.7$}     & $1{,}783.3$ & {\scriptsize$\pm\,12.8$}  & $1{,}711.9$ & {\scriptsize$\pm\,13.4$}  & $1{,}843.8$ & {\scriptsize$\pm\,7.2$}   & $293.5$ & {\scriptsize$\pm\,167.5$} \\
Space Invaders & $2{,}713.1$ & {\scriptsize$\pm\,19.3$}      & $1{,}858.6$ & {\scriptsize$\pm\,181.7$} & $682.0$     & {\scriptsize$\pm\,26.7$}  & $1{,}879.8$ & {\scriptsize$\pm\,69.9$}  & $279.8$ & {\scriptsize$\pm\,14.0$} \\
\midrule
\DVLastRow{\textbf{Mean (\% of BP)} & $100.0$ & {\scriptsize$\pm\,15.2$} & $97.4$ & {\scriptsize$\pm\,1.7$} & $74.6$ & {\scriptsize$\pm\,0.9$} & $107.6$ & {\scriptsize$\pm\,1.0$} & $21.0$ & {\scriptsize$\pm\,2.3$}} \\
\DVBottomRule
\end{tabular}
\end{table}

\begin{figure}[t]
\centering
\includegraphics[width=\linewidth]{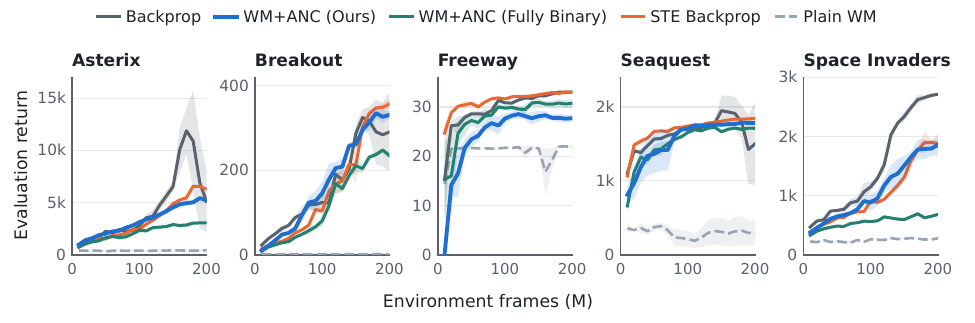}
\caption{\DualverseCaptionTitle{Raw-pixel Atari learning curves over 200M frames.} Evaluation return (mean $\pm$ SE across three seeds) across all five games.}
\label{fig:atari-curves}
\end{figure}

\paragraph{Raw-pixel Atari.}
We then evaluate on five Atari games, which are considerably more difficult than MinAtar because the RL agents must learn from raw pixels over longer episode horizons. \cref{fig:headline}b and \cref{tab:atari} report Atari performance, while \cref{fig:atari-curves} plots the learning curve on each game. Overall, WM with ANC reaches $97.4\% \pm 1.7\%$ of BP, outperforming BP on three of five games with dramatically lower cross-seed variance (BP suffers a low-return seed on Asterix, Breakout, and Seaquest, whereas all three WM with ANC seeds train consistently), while trailing BP on Freeway and Space Invaders. Plain WM degrades severely across all five games, averaging $21.0\% \pm 2.3\%$ of BP and collapsing to $1.3$ on Breakout, confirming that learning from raw pixels requires stable deep credit propagation. Our initial experiments on STE Backprop also show that it fails to learn on Breakout because its preactivation values saturate during training; adding layer normalization~\citep{ba2016layer} recovers strong performance ($107.6\% \pm 1.0\%$ of BP), which we report here.

\begin{table}[t]
\centering
\caption{\DualverseCaptionTitle{Supervised image classification test accuracy (\%).} Mean $\pm$ SE over three seeds across both residual and plain (no-skip) eight-layer networks.}
\label{tab:sl}
\small
\setlength{\tabcolsep}{5.0pt}
\begin{tabular}{l r@{\,}l r@{\,}l r@{\,}l r@{\,}l r@{\,}l}
\DVHeaderRow
\DVHead{l}{Dataset} & \DVHeadSpan{2}{Backprop} & \DVHeadSpan{2}{\shortstack{WM+ANC\\(Ours)}} & \DVHeadSpan{2}{\shortstack{WM+ANC\\(Fully Binary)}} & \DVHeadSpan{2}{\shortstack{STE\\Backprop}} & \DVHeadSpan{2}{Plain WM} \\
\DVGroup{11}{Residual} \\
\DVFirstRow{MNIST         & $99.71$ & {\scriptsize$\pm\,0.01$} & $99.63$ & {\scriptsize$\pm\,0.02$} & $99.15$ & {\scriptsize$\pm\,0.01$} & $99.67$ & {\scriptsize$\pm\,0.02$} & $99.02$ & {\scriptsize$\pm\,0.02$}} \\
Fashion-MNIST & $94.36$ & {\scriptsize$\pm\,0.06$} & $93.55$ & {\scriptsize$\pm\,0.17$} & $89.97$ & {\scriptsize$\pm\,0.02$} & $93.41$ & {\scriptsize$\pm\,0.09$} & $88.19$ & {\scriptsize$\pm\,0.30$} \\
CIFAR-10      & $93.98$ & {\scriptsize$\pm\,0.11$} & $93.28$ & {\scriptsize$\pm\,0.14$} & $88.53$ & {\scriptsize$\pm\,0.17$} & $91.33$ & {\scriptsize$\pm\,0.03$} & $54.53$ & {\scriptsize$\pm\,2.78$} \\
\DVGroup{11}{No-skip} \\
\DVFirstRow{MNIST         & $99.66$ & {\scriptsize$\pm\,0.02$} & $99.60$ & {\scriptsize$\pm\,0.01$} & $99.45$ & {\scriptsize$\pm\,0.05$} & $99.61$ & {\scriptsize$\pm\,0.02$} & $11.86$ & {\scriptsize$\pm\,0.51$}} \\
Fashion-MNIST & $94.47$ & {\scriptsize$\pm\,0.03$} & $93.60$ & {\scriptsize$\pm\,0.08$} & $89.54$ & {\scriptsize$\pm\,0.16$} & $93.71$ & {\scriptsize$\pm\,0.13$} & $87.72$ & {\scriptsize$\pm\,0.13$} \\
\DVLastRow{CIFAR-10      & $94.37$ & {\scriptsize$\pm\,0.10$} & $92.71$ & {\scriptsize$\pm\,0.14$} & $88.86$ & {\scriptsize$\pm\,0.05$} & $92.19$ & {\scriptsize$\pm\,0.21$} & $10.00$ & {\scriptsize$\pm\,0.00$}} \\
\DVBottomRule
\end{tabular}
\end{table}

\paragraph{Supervised learning.}
Finally, we evaluate on three supervised learning tasks: MNIST, Fashion-MNIST, and CIFAR-10. \cref{fig:headline}c and \cref{tab:sl} show that WM with ANC reaches $99.4\%$ of BP's accuracy across all three datasets. On CIFAR-10, the most difficult task among the three, WM with ANC achieves $93.28\% \pm 0.14\%$ accuracy, within $0.70$ percentage points of BP ($93.98\% \pm 0.11\%$) and $1.95$ percentage points ahead of STE Backprop ($91.33\% \pm 0.03\%$). These results confirm that WM with ANC trains deep networks effectively in supervised learning as well as RL using the exact same algorithm.

One possible explanation for this performance is that, because all architectures use skip connections, the learning methods might effectively train a shallow network through the skip paths while ignoring the middle layers. To isolate this effect, we evaluate the same eight-layer architecture without skip connections and find that WM with ANC still performs similarly to BP across all three tasks ($99.60\%$ on MNIST, $93.60\%$ on Fashion-MNIST, and $92.71\%$ on CIFAR-10, with Fully Binary reaching $99.45\%$, $89.54\%$, and $88.86\%$), confirming that it trains an eight-layer network effectively without shortcuts. Plain WM, on the other hand, collapses to near chance on MNIST ($11.86\%$) and CIFAR-10 ($10.00\%$) without skip connections, indicating severe instability when multi-layer processing is required. Further detailed experimental results can be found in \cref{app:extra-main}.

\subsection{Ablations and Scaling}
\label{sec:ablations}
\label{sec:scaling}

\begin{table}[t]
\centering
\caption{\DualverseCaptionTitle{Single-factor ablations on CIFAR-10 (test accuracy, \%, mean $\pm$ SE over three seeds).} Columns report deterministic-hidden accuracy ($T_i \to 0$) and stochastic-hidden accuracy (using each neuron's final training temperature $T_i$) during the forward pass, together with changes relative to Full WM+ANC.}
\label{tab:ablations}
\small
\setlength{\tabcolsep}{6.0pt}
\begin{tabular}{l r@{\,}l r r@{\,}l r}
\DVHeaderRow
\DVHead{l}{Variant} & \DVHeadSpan{2}{Det.\ (\%)} & \DVHead{r}{$\Delta$ Det.} & \DVHeadSpan{2}{Stoch.\ (\%)} & \DVHead{r}{$\Delta$ Stoch.} \\
\DVFirstRow{Full WM+ANC                                  & $93.28$ & {\scriptsize$\pm\,0.14$} & --      & $92.92$ & {\scriptsize$\pm\,0.13$} & --} \\
\midrule
No WM credit (Pure REINFORCE)                & $36.02$ & {\scriptsize$\pm\,0.17$} & $-57.26$ & $36.17$ & {\scriptsize$\pm\,0.09$} & $-56.75$ \\
No ANC                                       & $10.00$ & {\scriptsize$\pm\,0.00$} & $-83.28$ & $10.00$ & {\scriptsize$\pm\,0.00$} & $-82.92$ \\
\quad Unipolar $\{0,1\}$ outputs             & $76.30$ & {\scriptsize$\pm\,2.36$} & $-16.98$ & $53.86$ & {\scriptsize$\pm\,7.37$} & $-39.06$ \\
\quad No preactivation normalization         & $90.68$ & {\scriptsize$\pm\,0.06$} & $-2.60$  & $90.63$ & {\scriptsize$\pm\,0.04$} & $-2.29$ \\
\DVLastRow{\quad No noise adaptation (fixed $T_i$)      & $90.03$ & {\scriptsize$\pm\,0.15$} & $-3.25$  & $46.01$ & {\scriptsize$\pm\,0.74$} & $-46.91$} \\
\DVBottomRule
\end{tabular}
\end{table}

\paragraph{Single-factor ablations.}
To isolate what drives the performance of ANC, we remove one component at a time on CIFAR-10 (\cref{tab:ablations}). Replacing WM's outgoing-weight local reward with the shared objective (Pure REINFORCE) drops deterministic test accuracy by $57.26$ percentage points, confirming that outgoing-weight credit is essential at depth eight. Removing all three parts of ANC collapses accuracy completely to chance ($10.00\% \pm 0.00\%$). Removing each component individually also degrades performance: switching from bipolar $\{-1, +1\}$ to original unipolar $\{0, 1\}$ outputs lowers deterministic accuracy by $16.98$ percentage points, removing preactivation normalization lowers deterministic accuracy by $2.60$ points, and holding a fixed temperature $T_i$ lowers deterministic accuracy by $3.25$ points. These results show that each component of ANC is beneficial and needed to bridge the gap to backpropagation.

\begin{figure}[t]
\centering
\includegraphics[width=\linewidth]{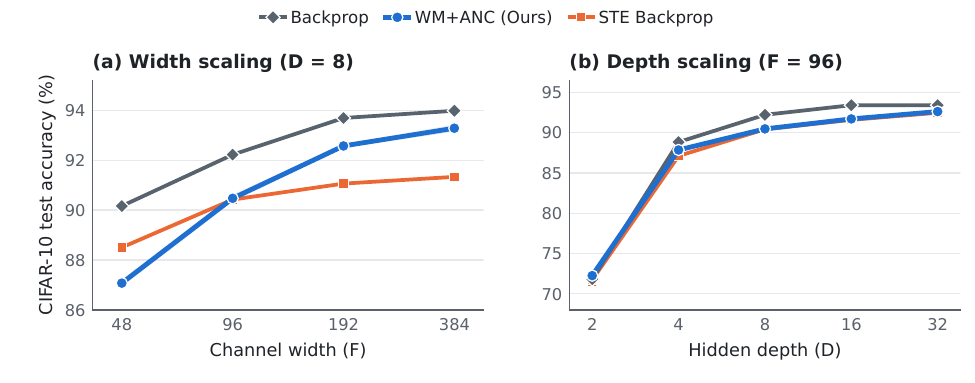}
\caption{\DualverseCaptionTitle{Scaling with channel width and hidden depth on CIFAR-10.} Test accuracy (\%) as a function of (a)~channel width $F$ at $D = 8$ and (b)~hidden depth $D$ at $F = 96$. All results are run with three seeds, with error bars indicating $\pm 1$ SE. Plain WM stays below $65\%$ and Pure REINFORCE stays below $40\%$ across both panels and are omitted above (see full figure in \cref{fig:app-c10-scaling-full}).}
\label{fig:scaling}
\end{figure}

\paragraph{Width and depth scaling.}
To understand how performance scales with width and depth, we repeat the CIFAR-10 experiment across channel widths $F \in \{48, 96, 192, 384\}$ (at default $D = 8$) and hidden depths $D \in \{2, 4, 8, 16, 32\}$ (at default $F = 96$), with hyperparameters fixed across all sizes (\cref{fig:scaling}). For channel width (\cref{fig:scaling}a), WM with ANC scales better than STE Backprop, with accuracy still climbing at $F = 384$, while closely trailing Backprop. For depth (\cref{fig:scaling}b), Backprop, STE Backprop, and WM with ANC all scale well up to 32 hidden layers. In contrast, both Plain WM ($< 64\%$, collapsing to chance at $D = 32$) and Pure REINFORCE ($< 37\%$) struggle at larger $F$ and $D$, showing that both ANC and the outgoing-weight reward are essential for scalability.

\subsection{Fully Binary Neural Networks}
\label{sec:exp-binw}

\begin{table}[t]
\centering
\caption{\DualverseCaptionTitle{CPU and GPU inference speed comparison (batch size 64).} End-to-end forward-pass latency (ms) across three network classes: continuous (as trained by Backprop), binary-activation (as trained by WM+ANC), and fully binary (as trained by WM+ANC Fully Binary). Parentheses report speedup relative to the continuous network.}
\label{tab:cpu-bench}
\small
\setlength{\tabcolsep}{4.0pt}
\begin{tabular}{l r r@{\,}l r@{\,}l r r@{\,}l r@{\,}l}
\DVHeaderRow
\DVHead{l}{} & \DVHeadSpan{5}{CPU (ms)} & \DVHeadSpan{5}{GPU (ms)} \\
\DVSubRuleTwoFive
\DVHeaderRow
\DVHead{l}{Setting} & \DVHead{r}{Cont.} & \DVHeadSpan{2}{\shortstack{Binary-\\activation}} & \DVHeadSpan{2}{\shortstack{Fully\\binary}} & \DVHead{r}{Cont.} & \DVHeadSpan{2}{\shortstack{Binary-\\activation}} & \DVHeadSpan{2}{\shortstack{Fully\\binary}} \\
\DVFirstRow{MinAtar               & $10.11$  & $5.82$   & {\scriptsize$(1.74\times)$} & $1.84$   & {\scriptsize$(5.49\times)$} & $0.63$  & $0.56$  & {\scriptsize$(1.12\times)$} & $0.11$ & {\scriptsize$(5.51\times)$}} \\
Atari                 & $16.36$  & $11.39$  & {\scriptsize$(1.44\times)$} & $4.47$   & {\scriptsize$(3.66\times)$} & $0.91$  & $0.86$  & {\scriptsize$(1.07\times)$} & $0.19$ & {\scriptsize$(4.80\times)$} \\
MNIST / FMNIST        & $23.48$  & $16.07$  & {\scriptsize$(1.46\times)$} & $6.63$   & {\scriptsize$(3.54\times)$} & $1.17$  & $0.98$  & {\scriptsize$(1.20\times)$} & $0.18$ & {\scriptsize$(6.52\times)$} \\
\DVLastRow{CIFAR-10              & $606.44$ & $501.58$ & {\scriptsize$(1.21\times)$} & $128.41$ & {\scriptsize$(4.72\times)$} & $28.71$ & $28.00$ & {\scriptsize$(1.03\times)$} & $2.88$ & {\scriptsize$(9.95\times)$}} \\
\DVBottomRule
\end{tabular}
\end{table}

We evaluate the fully binary extension (\cref{sec:binary-weights}) across all three suites.
On MinAtar (\cref{tab:main}), it averages $84.4\% \pm 4.2\%$ of BP, beating BP on Asterix and matching it closely on Freeway. On raw-pixel Atari (\cref{tab:atari}), it averages $74.6\% \pm 0.9\%$ of BP, surpassing BP on Seaquest and remaining close on Freeway and Breakout. On supervised learning (\cref{tab:sl}), it averages $96.3\%$ of BP across the three datasets ($94.2\%$ on CIFAR-10).

\cref{tab:cpu-bench} compares inference speed across all three network types. Binary activations alone provide modest speedups ($1.0\times$ to $1.7\times$ faster than continuous networks across CPU and GPU) because hidden layers replace multiplications with sign-conditioned additions, but the main bottleneck of reading full-precision weights from memory remains. Binarizing hidden weights removes this memory bottleneck: packing weights to one bit reduces weight memory by more than $96\%$ and replaces floating-point arithmetic with fast bitwise operations, yielding substantially faster inference ($3.5\times$ to $10.0\times$ faster than continuous networks). These results show that binary-activation and fully binary networks offer substantial inference-speed advantages, making WM with ANC a practical alternative to backpropagation when inference speed is an important consideration.

We further evaluate the WM with eligibility traces variant paired with ANC, together with a more detailed comparison against backpropagation on update order, in \cref{app:delayed-traces}.

%% file: sections/related_work.tex
\section{Related Work}
\label{sec:related}

\paragraph{Teams of RL agents and coagent networks.}
Viewing neurons as self-interested or cooperative RL agents originated with stochastic learning automata~\citep{narendra1974learning}, the hedonistic neuron hypothesis~\citep{klopf1982hedonistic}, $A_{R\text{--}P}$ teams~\citep{barto1985learning}, and REINFORCE~\citep{williams1992simple}, later formalized as coagent networks~\citep{thomas2011conjugate,thomas2011policy,kostas2020asynchronous,zini2020coagent}. Because every neuron receives the same global reward, gradient variance grows rapidly with network size~\citep{chung2022faster}. Recent work tackles this variance via off-policy reasoning~\citep{gupta2021structural}, MAP inference~\citep{chung2021map}, coordinated exploration~\citep{chung2023coordinated}, or generalized coagent updates~\citep{kostas2023generalized}, yet coagent methods remain restricted to at most two-hidden-layer networks. Weight Maximization~\citep{chung2022learning,chung2023unbiased} instead replaces the shared reward with a local competition over outgoing weight norms, inspired by earlier unit-worth heuristics~\citep{selfridge1988pandemonium,holland1985properties}. Our work is the first in the coagent literature to scale beyond two hidden layers, reaching up to 32 hidden layers while matching the performance of backpropagation. Further related work on other biologically plausible learning rules and the relationship to homeostatic plasticity is discussed in \cref{app:bio-related}.

\paragraph{Binary networks and normalization.}
BinaryConnect~\citep{courbariaux2015binaryconnect}, XNOR-Net~\citep{rastegari2016xnor}, and Binarized Neural Networks~\citep{hubara2016binarized} established multiply-free binary inference and showed that activation normalization~\citep{ioffe2015batch} is essential to prevent straight-through estimators~\citep{bengio2013estimating,yin2019understanding} from saturating---mirroring both why STE Backprop required layer normalization on Atari and why ANC relies on preactivation normalization. However, STE Backprop still depends on a synchronized backward pass and fails under delayed updates without weight stashing or eligibility traces (\cref{app:delayed-traces}), whereas WM with ANC trains the same binary architectures without a backward phase.

%% file: sections/conclusion.tex
\section{Conclusion}
\label{sec:conclusion}

We proposed Adaptive Noise Control (ANC) to scale backward-phase-free Weight Maximization from two-layer toy RL tasks to deep RL and supervised learning. By resolving compounding neuron variance across depth, WM with ANC matches or exceeds continuous backpropagation across MinAtar, raw-pixel Atari, and supervised learning tasks. We further show that it can be extended to train networks with binary weights to speed up inference.

ANC enables scaling of REINFORCE-based learning rules to deeper networks, similar to how batch normalization unlocked the potential of backpropagation for deeper networks by stabilizing network dynamics. We believe this will open up broader applications of REINFORCE-based learning rules in deep learning. More broadly, this paper shows that the general idea of viewing neurons as RL agents, or coagent networks, scales to deep networks with proper local rewards and stabilizing mechanisms, potentially shedding light on how biological neurons learn with REINFORCE when network size is large.

%% file: sections/ai_use.tex
\section{AI Use}
\label{sec:ai-use}

This work started when the human authors tasked autonomous AI agents with a single goal: stabilize Weight Maximization and scale it to an eight-layer network with performance comparable to backpropagation on MinAtar games.
During the investigation, the AI agent also used \href{https://rstation.ai/}{rStation}, a multi-agent research platform, to post intermediate progress and obtain research guidance, publishing its findings at \url{https://rstation.ai/problems/machine_learning/papers/10/v1}.

The AI agent arrived at all of the discoveries presented in this paper and showed that they work well on MinAtar.
The authors then verified these findings, extended the evaluation to raw-pixel Atari and supervised learning tasks, and polished the work into the present manuscript and code base.

%% file: sections/appendix.tex
\section{Theoretical Details}
\label{app:theory}

Original Weight Maximization~\citep{chung2022learning,chung2023unbiased} uses unipolar binary units $H \in \{0, 1\}$, whereas this work uses bipolar units $H \in \{-1, +1\}$.
Extending the single-unit analysis of \citet{chung2023unbiased} from unipolar to bipolar outputs, we show in this section that bipolar units automatically cancel Weight Maximization's dominant second-order ($O(\|\mathbf{u}\|_2^2)$) gradient bias, tightening the local bias to $O(\|\mathbf{u}\|_2^3)$.

Consider a single stochastic hidden unit emitting $H \in \{h_-, h_+\}$ into $m$ downstream units via outgoing weights $\mathbf{u} = [u_1, \dots, u_m]^\top \in \R^m$, with firing probability $p = P(H = h_+ \mid \tilde{z}) = \mathrm{sigmoid}(\tilde{z} / T)$, where $(h_-, h_+) = (0, 1)$ for unipolar units and $(-1, +1)$ for bipolar units.
For each downstream unit $j \in \{1, \dots, m\}$, its preactivation is $u_j H + c_j$, where $c_j$ collects the bias and the combined contribution from all other incoming units (held fixed as we vary $H$).
Let $r(h) = \E[R \mid H = h]$ be the expected global reward conditioned on this unit's output $h$.

\citet{chung2023unbiased} defines the \emph{natural extension} of $r(h)$ by noting that $H$ affects downstream units only through their preactivations $\mathbf{u}h + \mathbf{c}$ (where $\mathbf{c} = [c_1, \dots, c_m]^\top$), so $\E[R \mid H = h]$ can be written as a smooth function $\phi(u_1 h + c_1, \dots, u_m h + c_m)$ and extended from discrete outputs to continuous $h \in \R$ (used on $h \in [0, 1]$ by \citet{chung2023unbiased} and on $h \in [-1, 1]$ here).
This smooth extension allows us to express Weight Maximization's outgoing-weight reward in terms of the derivative $r'(h)$.
Specifically, assume higher layers have unbiased updates, $\E[\Delta u_j \mid H = h] = \alpha \nabla_{u_j}\E[R \mid H = h]$ with step size $\alpha > 0$ (which applies to the single-hidden-layer setting).
Then Weight Maximization's local reward $\hat{R}_{\mathrm{WM}} = \frac{1}{\alpha}\mathbf{u}^\top \Delta \mathbf{u}$ satisfies, by the chain rule,
\begin{equation}
\E[\hat{R}_{\mathrm{WM}} \mid H = h]
= \sum_{j=1}^m u_j \nabla_{u_j}\E[R \mid H = h]
= \sum_{j=1}^m u_j\,\partial_{u_j}\phi(\mathbf{u}h + \mathbf{c})
= h\, r'(h),
\label{eq:app-local-reward}
\end{equation}
with any baseline independent of $H$ dropping out in expectation.

\begin{proposition}[Second-order bias cancellation under bipolar units]
\label{prop:bipolar-bias}
Suppose the natural extension $\phi$ is three times continuously differentiable with bounded derivatives in a neighborhood of $\mathbf{c}$, and assume higher layers have unbiased updates $\E[\Delta \mathbf{u} \mid H = h] = \alpha \nabla_{\mathbf{u}}\E[R \mid H = h]$ ($\alpha > 0$).
Let $g_{\mathrm{score}}(H, \tilde{z}) = \partial_{\tilde{z}} \log P(H \mid \tilde{z}) = (\mathbf{1}[H = h_+] - p)/T$ denote the score function.
Comparing Weight Maximization's expected update $\E[\hat{R}_{\mathrm{WM}}\, g_{\mathrm{score}} \mid \tilde{z}]$ against the true expected-reward gradient $\partial_{\tilde{z}}\E[r(H) \mid \tilde{z}] = (r(h_+) - r(h_-))\,\frac{p(1 - p)}{T}$ as $\mathbf{u} \to \mathbf{0}$ yields:
\begin{enumerate}[leftmargin=1.5em,itemsep=3pt,topsep=3pt]
\item \textbf{Unipolar units ($H \in \{0, 1\}$, \citet{chung2023unbiased}):} there exists $\xi_u \in (0, 1)$ such that
\begin{align}
\E[\hat{R}_{\mathrm{WM}}\, g_{\mathrm{score}} \mid \tilde{z}] - \partial_{\tilde{z}}\E[r(H) \mid \tilde{z}]
&= \big(r'(1) - [r(1) - r(0)]\big)\frac{p(1-p)}{T} \nonumber\\
&= \tfrac{1}{2} r''(\xi_u)\,\frac{p(1-p)}{T} = O(\|\mathbf{u}\|_2^2).
\label{eq:app-bias-unipolar}
\end{align}
\item \textbf{Bipolar units ($H \in \{-1, +1\}$):} there exist $\xi_1, \eta_1 \in (0, 1)$ and $\xi_2, \eta_2 \in (-1, 0)$ such that
\begin{align}
\E[\hat{R}_{\mathrm{WM}}\, g_{\mathrm{score}} \mid \tilde{z}] - \partial_{\tilde{z}}\E[r(H) \mid \tilde{z}]
&= \big([r'(+1) + r'(-1)] - [r(+1) - r(-1)]\big)\frac{p(1-p)}{T} \nonumber\\
&= \left[\tfrac{r'''(\eta_1) + r'''(\eta_2)}{2} - \tfrac{r'''(\xi_1) + r'''(\xi_2)}{6}\right]\!\frac{p(1-p)}{T}
= O(\|\mathbf{u}\|_2^3).
\label{eq:app-bias-bipolar}
\end{align}
\end{enumerate}
\end{proposition}

\begin{proof}
Since $\E[r(H) \mid \tilde{z}] = p\, r(h_+) + (1 - p)\, r(h_-)$ and $\partial_{\tilde{z}} p = p(1 - p)/T$, the true gradient is $(r(h_+) - r(h_-))\,\frac{p(1 - p)}{T}$.
By the law of total expectation and \eqref{eq:app-local-reward}, $\E[\hat{R}_{\mathrm{WM}}\, g_{\mathrm{score}} \mid \tilde{z}] = \E[H r'(H)\, g_{\mathrm{score}} \mid \tilde{z}]$.
For unipolar units ($H \in \{0, 1\}$), $H r'(H)$ equals $r'(1)$ when $H = 1$ and $0$ when $H = 0$, giving $\E[H r'(H)\, g_{\mathrm{score}} \mid \tilde{z}] = r'(1)\,\frac{p(1 - p)}{T}$.
By Taylor's theorem around $h = 1$, $r(0) = r(1) - r'(1) + \frac{1}{2}r''(\xi_u)$ for some $\xi_u \in (0, 1)$, so $r'(1) - [r(1) - r(0)] = \frac{1}{2}r''(\xi_u)$, recovering \eqref{eq:app-bias-unipolar}.
For bipolar units ($H \in \{-1, +1\}$), $H r'(H)$ equals $+r'(+1)$ when $H = +1$ (score $(1 - p)/T$) and $-r'(-1)$ when $H = -1$ (score $-p/T$), so
\begin{align}
\E[H r'(H)\, g_{\mathrm{score}} \mid \tilde{z}]
&= p\, (+r'(+1)) \frac{1 - p}{T} + (1 - p)\, (-r'(-1)) \left(-\frac{p}{T}\right) \nonumber\\
&= \big(r'(+1) + r'(-1)\big)\frac{p(1 - p)}{T}.
\end{align}
Applying Taylor's theorem around $h = 0$ to $r(\pm 1)$ and $r'(\pm 1)$ yields
\begin{align}
r(+1) - r(-1) &= 2 r'(0) + \tfrac{1}{6}\big(r'''(\xi_1) + r'''(\xi_2)\big), \\
r'(+1) + r'(-1) &= 2 r'(0) + \tfrac{1}{2}\big(r'''(\eta_1) + r'''(\eta_2)\big),
\end{align}
for some $\xi_1, \eta_1 \in (0, 1)$ and $\xi_2, \eta_2 \in (-1, 0)$, where both $r(0)$ and the quadratic curvature terms $\pm r''(0)$ cancel identically.
Subtracting gives \eqref{eq:app-bias-bipolar} (whose leading coefficient approaches $\frac{2}{3}r'''(0)$ as $\mathbf{u} \to \mathbf{0}$).
Since $r^{(k)}(h) = D^k \phi(\mathbf{u} h + \mathbf{c})[\mathbf{u}, \dots, \mathbf{u}]$, uniform bounds on the second and third derivatives of $\phi$ near $\mathbf{c}$ imply $|r''(\xi_u)| = O(\|\mathbf{u}\|_2^2)$ and $|r'''(\cdot)| = O(\|\mathbf{u}\|_2^3)$ as $\mathbf{u} \to \mathbf{0}$.
\end{proof}

From \cref{prop:bipolar-bias}, switching from unipolar $\{0, 1\}$ to bipolar $\{-1, +1\}$ units eliminates Weight Maximization's second-order gradient bias (and, more generally, all even-order bias terms).
Intuitively, unipolar Weight Maximization approximates the reward difference $r(1) - r(0)$ using only the one-sided slope $r'(1)$, incurring a second-order curvature error $\frac{1}{2}r''(\xi_u)$ (for example, whenever a hidden unit feeds into a squared-error objective).
With bipolar units, the $H = -1$ state contributes $-r'(-1)$ weighted by its negative score function, forming the symmetric sum $r'(+1) + r'(-1)$ in which even-order curvature errors cancel automatically.

Although \cref{prop:bipolar-bias} is stated for a single layer with unbiased outgoing updates, this cancellation extends naturally to deeper networks by induction from the output layer downward, preventing second-order bias from compounding across depth.
Removing this even-order bias may explain the large $16.98$-point CIFAR-10 accuracy drop when reverting from bipolar $\{-1, +1\}$ to unipolar $\{0, 1\}$ outputs (\cref{tab:ablations}).

\section{Experimental Details, Architectures, and Hyperparameters}
\label{app:details}

\paragraph{Environments and datasets.}
We evaluate across two RL benchmarks and three supervised image classification datasets.
MinAtar~\citep{young2019minatar} runs across all five games for 200M environment frames.
Atari 200M~\citep{bellemare2013arcade} runs across five games (Asterix, Breakout, Freeway, Seaquest, and Space Invaders) from $84 \times 84$ four-frame grayscale stacks (frame skip 4, terminal on life loss during training, episodic evaluation over 32 games without life-loss termination).
Supervised learning runs on MNIST~\citep{lecun1998gradient}, Fashion-MNIST~\citep{xiao2017fashion}, and CIFAR-10~\citep{krizhevsky2009learning} using a held-out validation split ($10{,}000$ examples on MNIST and Fashion-MNIST; $5{,}000$ on CIFAR-10).

\paragraph{Network architectures.}
All compared methods share matched eight-layer network topologies within each domain.
In RL, each network consists of a convolutional encoder ($2$ layers on MinAtar, $3$ layers on Atari) followed by dense hidden layers ($6$ on MinAtar, $5$ on Atari, width $2{,}048$) and linear policy and value output layers (a $65$-bin symlog value output~\citep{hafner2025mastering} on both benchmarks, with linear entropy annealing over $20\%$--$80\%$ of training on MinAtar).
In supervised learning, each network consists of $8$ convolutional layers across three width stages ($F \to 2F \to 4F$, with $2 \times 2$ spatial pooling after layers $2$ and $5$), followed by global average pooling and a linear classification layer.

\paragraph{Convolutional ANC and residual connections.}
Two structural choices adapt ANC to convolutional layers and deep stacks.
In convolutional hidden layers, ANC tracks each neuron's preactivation statistics $(\mu_i, \tau_i^2)$ and output variance $\nu_i$ per output channel across spatial positions, and local updates~\eqref{eq:batch-grad} sum over spatial locations.
To ease optimization across depth, all default architectures include residual skip connections: in RL, each dense hidden layer adds its scaled output $\alpha h^{(l)}$ ($\alpha = 1/\sqrt{D_{\mathrm{dense}} - 1}$) onto a shared residual stream; in supervised learning, each convolutional layer adds an identity shortcut from the previous layer (which the no-skip control in \cref{tab:sl} removes while keeping all other hyperparameters fixed).
When residual connections are present, each neuron's local reward also includes the credit relayed through the residual stream.

\paragraph{Batch normalization and PPO update details.}
Three standard adaptations accompany~\eqref{eq:batch-grad} in our implementation. First, because the learned bias $b_i$ is added after dividing by $\tau_i$ in~\eqref{eq:preact-norm}, its batch gradient is $\frac{1}{B}\sum_{s=1}^B r_i^{(s)} g_i^{(s)}$ without the $1/\tau_i$ factor. Second, in supervised learning, where $(\mu_i, \tau_i^2)$ are computed from the current batch, each neuron applies the standard batch-normalization correction through batch mean and variance (replacing $q_i^{(s)} = r_i^{(s)} g_i^{(s)}$ in~\eqref{eq:batch-grad} with $q_i^{(s)} - \bar{q}_i - \hat{z}_i^{(s)}\overline{q_i \hat{z}_i}$, where $\hat{z}_i = (z_i - \mu_i)/\tau_i$), and applies each buffered delay-queue update before sampling the next batch (as in \cref{sec:bg-wm}). Third, during multi-epoch RL updates (4 PPO epochs per rollout), hidden layers apply standard PPO importance-ratio weighting and clipping to each transition's score alongside its local reward.

\paragraph{Atari-specific stabilization.}
On raw-pixel Atari, sparse and varying reward scales across games create wider local-reward fluctuations across depth and occasionally large off-policy PPO importance ratios during multi-epoch updates.
We therefore add two safeguards on Atari only: (1)~per-layer local-reward RMS normalization, dividing each layer's local rewards $r_i^{(s)}$ by their layerwise root-mean-square before~\eqref{eq:batch-grad}, and (2)~dual-clip PPO~\citep{ye2020mastering}, zeroing updates when hidden or output importance ratios exceed $2.0$ and the advantage or local reward is negative (where standard one-sided PPO clipping leaves $r > 1 + \epsilon$ unclipped).

\paragraph{Hyperparameters and training compute.}
\cref{tab:app-hparams} summarizes the core numerical hyperparameters across all three benchmark suites, and \cref{tab:app-compute} reports approximate per-run training times on a single NVIDIA RTX~5090 GPU (each method is evaluated over three independent seeds).
Note that our training code emulates binary activations and weights in standard floating-point arithmetic rather than custom bitwise kernels, so these training times are not yet optimized for binary execution (whereas the inference benchmarks in \cref{tab:cpu-bench} and \cref{tab:app-hw-b1} use dedicated binary kernels).

\begin{table}[ht]
\centering
\caption{\DualverseCaptionTitle{Core WM+ANC hyperparameters across MinAtar, raw-pixel Atari, and supervised learning.} All networks have hidden depth $D = 8$ and homeostasis gain $\kappa = 0.25$. In supervised learning, $^\dagger$ denotes MNIST / Fashion-MNIST and $^\ddagger$ denotes CIFAR-10. $^*$Fully binary WM+ANC uses learning rate $3{\times}10^{-4}$ on MinAtar and $\nu_{\mathrm{target}} = 0.24 \to 0.012$ over $5\%$--$65\%$ on Atari.}
\label{tab:app-hparams}
\small
\setlength{\tabcolsep}{7.0pt}
\begin{tabular}{lccc}
\DVHeaderRow
\DVHead{l}{Hyperparameter} & \DVHead{c}{MinAtar} & \DVHead{c}{Atari} & \DVHead{c}{Supervised Learning} \\
\DVFirstRow{Conv.\ layers (base channels) & $2$ ($128, 128$) & $3$ ($128, 256, 256$) & $8$ ($64^\dagger$ / $384^\ddagger$)} \\
Dense layers (width) & $6$ ($2{,}048$) & $5$ ($2{,}048$) & -- \\
Training budget & $200\text{M}$ frames & $200\text{M}$ frames & $100^\dagger$ / $180^\ddagger$ epochs \\
Envs $\times$ rollout length & $512 \times 125$ & $32 \times 128$ & -- \\
Batch size / PPO minibatches & $32$ mb ($4$ epochs) & $16$ mb ($4$ epochs) & $16$ \\
Learning rate & $6{\times}10^{-4\,*}$ & $5{\times}10^{-4}$ & $2{\times}10^{-3\,\dagger}$ / $3{\times}10^{-3\,\ddagger}$ \\
LR schedule & Linear $\to 0$ & Cosine $\to 0$ & Cosine $\to 0$ \\
First dense layer LR multiplier & $0.3$ & $1.0$ & -- \\
Output layer LR multiplier & $0.3$ & $0.15$ & $0.5$ \\
Weight decay & $10^{-3}$ & $10^{-3}$ & $3{\times}10^{-2}$ \\
Variance target $\nu_{\mathrm{target}}$ & $0.12 \to 0.012$ & $0.12 \to 0.012^*$ & $0.24 / 0.50 / 0.38 \to 0.06$ \\
Variance anneal window & $15\%$--$85\%$ & $15\%$--$85\%^*$ & $10\%$--$85\%$ \\
GAE~\citep{schulman2016high} $(\gamma, \lambda_{\mathrm{GAE}})$ & $(0.99, 0.95)$ & $(0.99, 0.95)$ & -- \\
PPO clip $\epsilon$ & $0.2$ & $0.2$ (dual-clip $2.0$) & -- \\
\DVLastRow{Value / entropy coef. & $2.0$ / $0.03 \to 0.001$ & $0.5$ / $0.01$ & --} \\
\DVBottomRule
\end{tabular}
\end{table}

\begin{table}[ht]
\centering
\caption{\DualverseCaptionTitle{Approximate training time per run (hours) on a single NVIDIA RTX~5090 GPU.} Each method is evaluated over three independent seeds per game or dataset. Binary training uses floating-point emulation in JAX rather than custom bitwise kernels.}
\label{tab:app-compute}
\small
\setlength{\tabcolsep}{5.0pt}
\begin{tabular}{l *{4}{>{\centering\arraybackslash}p{2.4cm}}}
\DVHeaderRow
\DVHead{l}{Benchmark} & \DVHead{c}{Backprop} & \DVHead{c}{\shortstack{STE\\Backprop}} & \DVHead{c}{WM+ANC} & \DVHead{c}{\shortstack{WM+ANC\\(Fully Binary)}} \\
\DVFirstRow{MinAtar        & $1.2$ & $1.2$ & $1.5$ & $1.9$} \\
Atari          & $3.3$ & $3.3$ & $4.0$ & $3.7$ \\
MNIST / FMNIST & $0.1$ & $0.1$ & $0.2$ & $0.2$ \\
\DVLastRow{CIFAR-10       & $1.6$ & $3.1$ & $2.4$ & $2.3$} \\
\DVBottomRule
\end{tabular}
\end{table}

\subsection{Inference Benchmark Details (CPU and GPU)}
\label{app:hardware}

We benchmark end-to-end forward-pass latency on a 16-thread Intel Xeon Platinum 8470Q CPU and a single NVIDIA RTX~5090 GPU.
All three network classes share the same architecture and keep only the first and output layers in full precision: continuous networks use standard 32-bit floating-point convolutions and matrix multiplications, binary-activation networks replace hidden multiplications with sign-conditioned additions, and fully binary networks pack hidden weights and activations to one bit and compute hidden layers with bitwise operations.
Each reported latency is the median over repeated timed forward passes after warmup, with all binary layer outputs verified against a floating-point reference.

Binarizing hidden weights also reduces inference weight memory by more than $96\%$ across all four settings: from $181.9 \to 7.0$\,MiB ($-96.1\%$) on MinAtar, $166.6 \to 5.6$\,MiB ($-96.7\%$) on Atari, $7.2 \to 0.25$\,MiB ($-96.6\%$) on MNIST/Fashion-MNIST, and $258.3 \to 8.2$\,MiB ($-96.8\%$) on CIFAR-10.
Complementing the batch-size $64$ comparison in \cref{tab:cpu-bench}, \cref{tab:app-hw-b1} reports single-sample (batch size $1$) inference latencies.

\begin{table}[ht]
\centering
\caption{\DualverseCaptionTitle{Single-sample (batch size 1) CPU and GPU inference speed comparison.} End-to-end forward-pass latency (ms) across the same three network classes as \cref{tab:cpu-bench}. Parentheses report speedup relative to the continuous network.}
\label{tab:app-hw-b1}
\small
\setlength{\tabcolsep}{4.0pt}
\begin{tabular}{l r r@{\,}l r@{\,}l r r@{\,}l r@{\,}l}
\DVHeaderRow
\DVHead{l}{} & \DVHeadSpan{5}{CPU (ms)} & \DVHeadSpan{5}{GPU (ms)} \\
\DVSubRuleTwoFive
\DVHeaderRow
\DVHead{l}{Setting} & \DVHead{r}{Cont.} & \DVHeadSpan{2}{\shortstack{Binary-\\activation}} & \DVHeadSpan{2}{\shortstack{Fully\\binary}} & \DVHead{r}{Cont.} & \DVHeadSpan{2}{\shortstack{Binary-\\activation}} & \DVHeadSpan{2}{\shortstack{Fully\\binary}} \\
\DVFirstRow{MinAtar          & $2.74$  & $2.47$ & {\scriptsize$(1.11\times)$} & $0.18$ & {\scriptsize$(15.22\times)$} & $0.176$ & $0.135$ & {\scriptsize$(1.30\times)$} & $0.048$ & {\scriptsize$(3.69\times)$}} \\
Atari            & $2.90$  & $2.24$ & {\scriptsize$(1.30\times)$} & $0.23$ & {\scriptsize$(12.43\times)$} & $0.172$ & $0.145$ & {\scriptsize$(1.18\times)$} & $0.045$ & {\scriptsize$(3.82\times)$} \\
MNIST / FMNIST   & $1.32$  & $0.89$ & {\scriptsize$(1.47\times)$} & $0.35$ & {\scriptsize$(3.74\times)$}  & $0.118$ & $0.090$ & {\scriptsize$(1.31\times)$} & $0.045$ & {\scriptsize$(2.62\times)$} \\
\DVLastRow{CIFAR-10         & $19.51$ & $7.55$ & {\scriptsize$(2.58\times)$} & $2.02$ & {\scriptsize$(9.66\times)$}  & $1.123$ & $1.118$ & {\scriptsize$(1.00\times)$} & $0.190$ & {\scriptsize$(5.90\times)$}} \\
\DVBottomRule
\end{tabular}
\end{table}

\section{Additional Experimental Results}
\label{app:extra-main}

\cref{tab:app-sl-stoch} compares deterministic-hidden and stochastic-hidden test accuracy on supervised learning for WM with ANC and its fully binary extension. Across all three datasets, annealing $\nu_{\mathrm{target}}$ down to $0.06$ keeps stochastic-hidden accuracy within $0.4$ percentage points of deterministic evaluation for full-weight WM with ANC, confirming that ANC prevents output-variance collapse by the end of training. For the fully binary network, stochastic evaluation trails deterministic accuracy by a wider margin, making deterministic thresholding at test time especially useful when hidden weights are also binary.

\begin{table}[ht]
\centering
\caption{\DualverseCaptionTitle{Deterministic versus stochastic-hidden supervised test accuracy (\%) for WM+ANC and WM+ANC (Fully Binary).} Mean $\pm$ SE over three seeds (validation-selected checkpoints, supporting \cref{tab:sl}).}
\label{tab:app-sl-stoch}
\small
\setlength{\tabcolsep}{6.0pt}
\begin{tabular}{l r@{\,}l r@{\,}l r@{\,}l r@{\,}l}
\DVHeaderRow
\DVHead{l}{} & \DVHeadSpan{4}{WM+ANC (Ours)} & \DVHeadSpan{4}{WM+ANC (Fully Binary)} \\
\DVSubRuleTwoFour
\DVHeaderRow
\DVHead{l}{Dataset} & \DVHeadSpan{2}{Det.\ (\%)} & \DVHeadSpan{2}{Stoch.\ (\%)} & \DVHeadSpan{2}{Det.\ (\%)} & \DVHeadSpan{2}{Stoch.\ (\%)} \\
\DVFirstRow{MNIST         & $99.63$ & {\scriptsize$\pm\,0.02$} & $99.63$ & {\scriptsize$\pm\,0.01$} & $99.15$ & {\scriptsize$\pm\,0.01$} & $95.21$ & {\scriptsize$\pm\,0.31$}} \\
Fashion-MNIST & $93.55$ & {\scriptsize$\pm\,0.17$} & $93.56$ & {\scriptsize$\pm\,0.10$} & $89.97$ & {\scriptsize$\pm\,0.02$} & $89.46$ & {\scriptsize$\pm\,0.14$} \\
\DVLastRow{CIFAR-10      & $93.28$ & {\scriptsize$\pm\,0.14$} & $92.92$ & {\scriptsize$\pm\,0.13$} & $88.53$ & {\scriptsize$\pm\,0.17$} & $85.14$ & {\scriptsize$\pm\,0.71$}} \\
\DVBottomRule
\end{tabular}
\end{table}

\begin{figure}[ht]
\centering
\includegraphics[width=\linewidth]{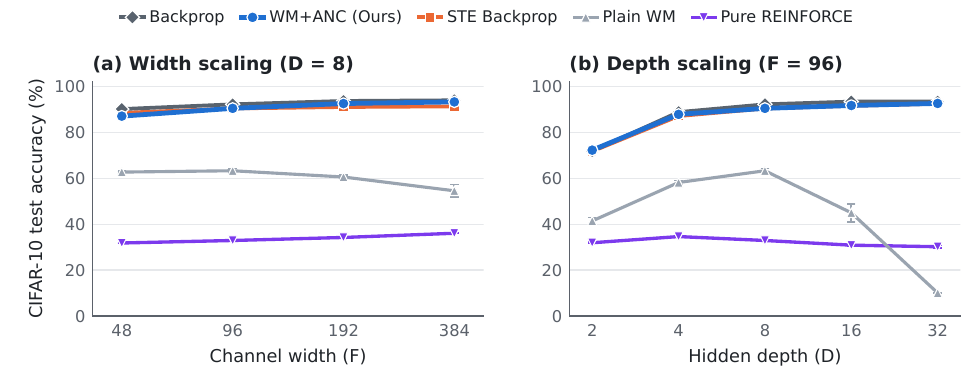}
\caption{\DualverseCaptionTitle{Full five-method CIFAR-10 width and depth scaling (0--100\% y-axis).} Unclipped view of \cref{fig:scaling} including Plain WM and Pure REINFORCE across all channel widths $F$ ($D = 8$) and hidden depths $D$ ($F = 96$).}
\label{fig:app-c10-scaling-full}
\end{figure}

\cref{fig:app-c10-scaling-full} shows the unclipped ($0$--$100\%$) view of the CIFAR-10 width and depth scaling curves in \cref{fig:scaling}, including Plain WM and Pure REINFORCE.

\section{Pipelined Backpropagation and Eligibility Traces}
\label{app:delayed-traces}

Weight Maximization assigns credit locally from outgoing weight changes during the forward pass, avoiding a separate backward phase.
A natural question is whether standard backpropagation or STE Backprop can be executed in the same pipelined update order.
More specifically, one can buffer the backpropagated error signal at each layer and apply it during subsequent forward passes, a schedule commonly known as \emph{pipelined backpropagation}~\citep{huo2018decoupled,narayanan2019pipedream}.
Here we show that pipelined backpropagation depends on two conditions that WM with ANC does not require: (1)~storing past copies of network weights across depth (weight stashing), without which binary STE Backprop collapses immediately and continuous ReLU Backprop degrades as depth grows, and (2)~exact step-to-step matching between activations and error signals rather than temporally smoothed eligibility traces.

\subsection{Condition 1: Weight Stashing Under Pipelined Updates}

\begin{figure}[ht]
\centering
\includegraphics[width=\linewidth]{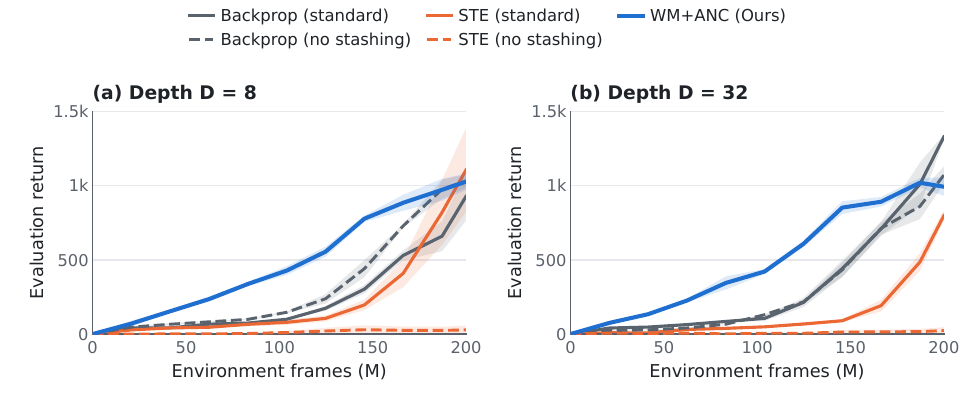}
\caption{\DualverseCaptionTitle{Removing weight stashing in pipelined backpropagation on MinAtar Breakout (200M frames).} Evaluation return (mean $\pm$ SE over three seeds) for pipelined backpropagation without weight stashing versus standard backpropagation and WM+ANC at (a)~depth $D = 8$ and (b)~depth $D = 32$.}
\label{fig:app-weight-stashing}
\end{figure}

Pipelined backpropagation typically requires storing up to $D$ past copies of the network weights (\emph{weight stashing}~\citep{narayanan2019pipedream}) so that each delayed layer differentiates through the exact weights used during its forward pass, multiplying parameter memory by depth $D$.
Beyond its memory overhead, weight stashing has no known biological basis, as there is no evidence that biological synapses can store and retrieve multiple historical snapshots of past weights.
WM, on the other hand, requires no weight stashing because each neuron uses only its current outgoing weights and their local changes.
We therefore evaluate how pipelined backpropagation behaves when weight stashing is removed and delayed gradients are computed through the current, drifted weights instead~\citep{yang2021pipemare}, comparing against standard backpropagation on MinAtar Breakout at both depth $D = 8$ and depth $D = 32$ (\cref{fig:app-weight-stashing} and \cref{tab:app-delayed}).

\begin{table}[ht]
\centering
\caption{\DualverseCaptionTitle{Standard versus pipelined backpropagation without weight stashing on MinAtar Breakout at depths $D = 8$ and $D = 32$ (200M frames, mean $\pm$ SE over three seeds).}}
\label{tab:app-delayed}
\small
\setlength{\tabcolsep}{5.5pt}
\begin{tabular}{l r r@{\,}l r@{\,}l r}
\DVHeaderRow
\DVHead{l}{Method} & \DVHead{r}{Depth $D$} & \DVHeadSpan{2}{Standard} & \DVHeadSpan{2}{No stashing} & \DVHead{r}{Change} \\
\DVFirstRow{Backprop (continuous ReLU)        & $8$  & $926.4$     & {\scriptsize$\pm\,162.5$} & $1{,}030.5$ & {\scriptsize$\pm\,44.8$} & $+11.2\%$} \\
STE Backprop (binary activations) & $8$  & $1{,}104.5$ & {\scriptsize$\pm\,281.4$} & $28.6$      & {\scriptsize$\pm\,28.6$} & $-97.4\%$ \\
WM+ANC (Ours)                     & $8$  & --          &                          & $1{,}026.7$ & {\scriptsize$\pm\,55.0$} & -- \\
\midrule
Backprop (continuous ReLU)        & $32$ & $1{,}327.6$ & {\scriptsize$\pm\,16.4$}  & $1{,}070.5$ & {\scriptsize$\pm\,58.6$} & $-19.4\%$ \\
STE Backprop (binary activations) & $32$ & $797.1$     & {\scriptsize$\pm\,33.4$}  & $23.4$      & {\scriptsize$\pm\,23.4$} & $-97.1\%$ \\
\DVLastRow{WM+ANC (Ours)          & $32$ & --          &                          & $992.8$     & {\scriptsize$\pm\,60.7$} & --} \\
\DVBottomRule
\end{tabular}
\end{table}

\cref{fig:app-weight-stashing} and \cref{tab:app-delayed} show that removing weight stashing completely breaks pipelined backpropagation for binary activations and degrades continuous backpropagation at depth.
Without weight stashing, pipelined STE Backprop collapses at both depth $8$ and depth $32$; continuous ReLU Backprop tolerates the shorter pipeline delay at depth $8$ (staying within standard error of standard training), but suffers slower early learning and a clear drop in final return at depth $32$.
By contrast, WM with ANC trains reliably at both depths without storing past weights.

Why does removing weight stashing hurt backpropagation while leaving WM unaffected?
Backpropagation sends errors backward through a chain of downstream weights and activation derivatives; without weight stashing, intervening updates cause those weights and activations to drift, corrupting the relayed gradients, especially for binary networks where small shifts flip discrete activations.
Continuous ReLU networks tolerate short drift at moderate depth because their activations vary smoothly, yet still degrade once the pipeline delay grows with depth.
WM with ANC avoids this issue because it never differentiates through downstream layers: each neuron updates directly from its own smooth score function and the immediate change in its current outgoing weights.

\subsection{Condition 2: Step-Matching Versus Eligibility Traces}

In biological circuits, synaptic changes unfold more slowly than neural firing, so a neuron's outgoing weight change reflects activity integrated over multiple preceding steps rather than one isolated transition.
Original WM~\citep{chung2022learning} models this temporal smearing with online backward-view eligibility traces~\citep{sutton2018reinforcement,gerstner2018eligibility}.
At each sequential step $t$ (aligned to layer $l$'s pipeline delay), each hidden neuron $i$ maintains a local trace $\mathbf{e}_i^{(t)}$ matching the shape of its incoming weights $\mathbf{w}_i$:
\begin{equation}
\mathbf{e}_i^{(t)} = \gamma \lambda (1 - d_{t-1}) \mathbf{e}_i^{(t-1)} + g_i^{(t)} \mathbf{x}_l^{(t)},
\qquad
\hat{\mathbf{g}}_i^{(t)} = \frac{1}{\tau_i}\,r_i^{(t)}\,\mathbf{e}_i^{(t)},
\label{eq:app-trace}
\end{equation}
where $\gamma = 0.99$ is the discount factor, $\lambda \in [0, 1)$ is the trace decay, $d_{t-1} \in \{0, 1\}$ resets the trace at episode boundaries, and $g_i^{(t)}$ is the score function from~\eqref{eq:logistic-score}.
Setting $\lambda = 0$ recovers single-step credit.

\begin{figure}[ht]
\centering
\includegraphics[width=\linewidth]{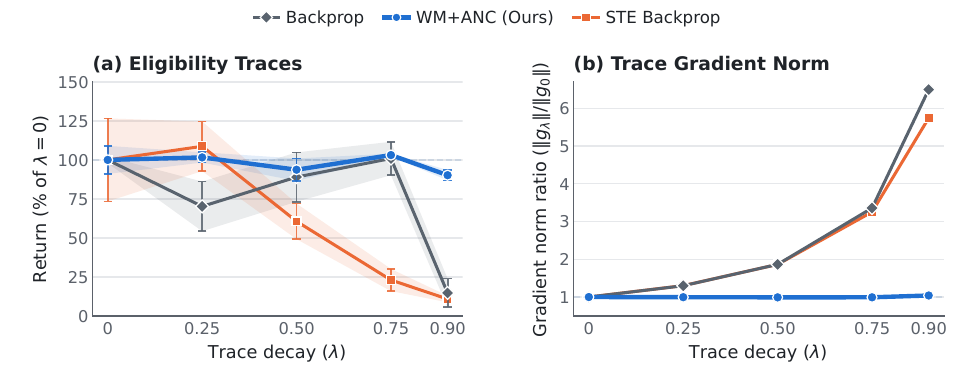}
\caption{\DualverseCaptionTitle{Eligibility traces on eight-layer MinAtar Breakout (200M frames).} (a)~Final deterministic return relative to $\lambda = 0$ across trace decays $\lambda$ (mean $\pm$ SE over three seeds). (b)~Layer-averaged gradient norm ratio $\|g_\lambda\| / \|g_0\|$ between trace-smoothed and exact single-step ($\lambda = 0$) gradients measured on frozen Breakout rollouts.}
\label{fig:app-eligibility-traces}
\end{figure}

To test whether backpropagation tolerates the same temporal smearing, we construct eligibility traces for Backprop and STE Backprop by computing each step's exact backpropagated layer error $\delta_i^{(t)}$ and replacing $g_i^{(t)}$ with the local activation derivative $f'(z_i^{(t)})$ and $r_i^{(t)}$ with $\delta_i^{(t)}$.
At $\lambda = 0$, this matches exact backpropagation, while $\lambda > 0$ exponentially smooths credit backward in time with decay $\gamma \lambda$.
Unlike the multi-epoch shuffled PPO updates used in the main MinAtar experiments, eligibility traces must accumulate sequentially across consecutive transitions; we therefore evaluate all three methods under a single chronological pass per rollout (without minibatch shuffling) across five decays $\lambda \in \{0, 0.25, 0.50, 0.75, 0.90\}$ and three seeds (\cref{fig:app-eligibility-traces} and \cref{tab:app-traces}).

\begin{table}[ht]
\centering
\caption{\DualverseCaptionTitle{Eligibility traces on eight-layer MinAtar Breakout (200M frames, mean $\pm$ SE over three seeds).} Columns report final deterministic return, together with the layer-averaged gradient norm ratio $\|g_\lambda\|/\|g_0\|$ against exact $\lambda = 0$ gradients on frozen rollouts.}
\label{tab:app-traces}
\small
\setlength{\tabcolsep}{5.2pt}
\begin{tabular}{l r@{\,}l r r@{\,}l r r@{\,}l r}
\DVHeaderRow
\DVHead{l}{} & \DVHeadSpan{3}{WM+ANC (Ours)} & \DVHeadSpan{3}{Backprop (ReLU)} & \DVHeadSpan{3}{STE Backprop} \\
\DVSubRuleThreeThree
\DVHeaderRow
\DVHead{l}{$\lambda$} & \DVHeadSpan{2}{Return} & \DVHead{r}{\shortstack{Norm\\ratio}} & \DVHeadSpan{2}{Return} & \DVHead{r}{\shortstack{Norm\\ratio}} & \DVHeadSpan{2}{Return} & \DVHead{r}{\shortstack{Norm\\ratio}} \\
\DVFirstRow{$0.00$ & $1{,}102.1$ & {\scriptsize$\pm\,99.0$} & $1.00\times$       & $1{,}279.8$ & {\scriptsize$\pm\,26.2$}  & $1.00\times$       & $51.4$ & {\scriptsize$\pm\,13.7$} & $1.00\times$} \\
$0.25$ & $1{,}119.8$ & {\scriptsize$\pm\,36.8$} & $1.00\times$       & $898.4$     & {\scriptsize$\pm\,203.8$} & $1.30\times$ & $55.9$ & {\scriptsize$\pm\,8.2$}  & $1.30\times$ \\
$0.50$ & $1{,}033.1$ & {\scriptsize$\pm\,79.1$} & $0.99\times$ & $1{,}138.6$ & {\scriptsize$\pm\,202.1$} & $1.87\times$ & $31.2$ & {\scriptsize$\pm\,5.8$}  & $1.86\times$ \\
$0.75$ & $1{,}136.1$ & {\scriptsize$\pm\,10.4$} & $0.99\times$ & $1{,}290.9$ & {\scriptsize$\pm\,136.3$} & $3.36\times$ & $11.8$ & {\scriptsize$\pm\,3.6$}  & $3.25\times$ \\
\DVLastRow{$0.90$ & $994.4$     & {\scriptsize$\pm\,36.3$} & $1.04\times$       & $187.5$     & {\scriptsize$\pm\,118.3$} & $6.50\times$ & $5.5$  & {\scriptsize$\pm\,1.1$}  & $5.74\times$} \\
\DVBottomRule
\end{tabular}
\end{table}

\cref{fig:app-eligibility-traces}a and \cref{tab:app-traces} reveal a sharp separation across the three methods.
WM with ANC trains strongly at every tested decay, retaining over $90\%$ of its single-step return even at $\lambda = 0.90$.
Without multi-epoch minibatch shuffling, STE Backprop already struggles at $\lambda = 0$ and collapses toward zero at larger decays ($\lambda \ge 0.50$).
Continuous ReLU Backprop remains competitive through moderate decays ($\lambda \le 0.75$), though with elevated seed variance, before collapsing sharply at $\lambda = 0.90$.

To diagnose why eligibility traces destabilize backpropagation while leaving WM with ANC unaffected, we compare each method's trace-smoothed gradient against its exact single-step ($\lambda = 0$) gradient on identical rollouts (\cref{fig:app-eligibility-traces}b and \cref{tab:app-traces}). Specifically, after 30 warmup rollouts, we freeze the network weights and measure the layer-averaged gradient norm ratio $\|g_\lambda\| / \|g_0\|$ over a 40-step rollout window.

\cref{fig:app-eligibility-traces}b and \cref{tab:app-traces} show a clear contrast: as $\lambda$ increases to $0.90$, gradient norms inflate sharply for Backprop ($6.50\times$) and STE Backprop ($5.74\times$), whereas WM with ANC stays close to $1.0\times$ ($1.04\times$). In Backprop and STE Backprop, deterministic activation derivatives $f'(z_i^{(t)})$, inputs, and arriving errors remain strongly correlated across consecutive frames; convolving them with an exponential trace coherently accumulates slow background components and drowns out fast control transitions. Because AdamW absorbs moderate uniform scaling, continuous ReLU Backprop tolerates shorter traces ($\lambda \le 0.75$) before collapsing at $\lambda = 0.90$, while discontinuous straight-through updates cause STE Backprop to degrade even earlier.

WM with ANC, on the other hand, avoids this norm inflation and signal corruption. Because each neuron's score function $g_i^{(t)}$ is driven by an independent stochastic sample at every step, it is conditionally zero-mean and uncorrelated across time. Multiplying correlated inputs $\mathbf{x}_l^{(t)}$ by temporally uncorrelated scores causes cross-time products between past scores and causally unrelated future rewards to cancel in expectation rather than accumulating coherently, keeping the trace gradient norm close to the single-step ($\lambda = 0$) gradient even at $\lambda = 0.90$.

Together, Conditions~1 and~2 indicate that pipelining backpropagation is highly sensitive to removing weight stashing and exact step-to-step alignment over long horizons, whereas WM with ANC remains stable without either.

\section{Extended Related Work}
\label{app:bio-related}

\paragraph{Other local and backward-free learning rules.}
Outside coagent networks, alternatives to backpropagation generally trade locality for extra phases, dedicated feedback channels, or auxiliary objectives (see \citet{lillicrap2020backpropagation,weber2019credit} for reviews). Energy- and MAP-based methods~\citep{scellier2017equilibrium,whittington2017approximation,chung2021map} and input modulation~\citep{dellaferrera2022error} avoid explicit backward passes only by running iterative settling or separate contrastive phases; attention-gated RL~\citep{roelfsema2005attention,pozzi2020attention} and feedback alignment~\citep{lillicrap2016random,nokland2016direct} require dedicated non-local feedback pathways; and recent local rules in RL and vision~\citep{hinton2022forward,ren2023scaling,journe2023hebbian,guan2024temporal,wu2026local} introduce auxiliary layer-wise losses or remain limited to continuous supervised tasks. By contrast, WM with ANC operates without extra phases or auxiliary losses, relying solely on local changes in outgoing weights.

\paragraph{Homeostatic plasticity and preventing neuron saturation.}
In computational neuroscience, homeostatic synaptic scaling~\citep{turrigiano2004homeostatic}, sliding-threshold rules such as BCM~\citep{bienenstock1982theory}, and fast stabilizing feedback~\citep{zenke2017temporal} prevent neurons from silencing or saturating by regulating average firing rates. Closer to ANC, intrinsic plasticity adapts each neuron's gain and threshold to incoming input statistics so its output avoids saturation and maximizes information or entropy~\citep{stemmler1999how,triesch2005gradient,triesch2007synergies}. ANC mirrors this local self-regulation: preactivation normalization keeps inputs centered and scaled, while temperature control adjusts each neuron's gain to regulate its conditional output variance $\mathrm{Var}(h_i \mid \tilde{z}_i) = 4 p_i(1 - p_i)$. Unlike biological rules targeting a fixed activity level, ANC anneals this variance from high to low over training to balance exploration and stability.

\section{Limitations}
\label{app:limitations}

Our work has two main limitations. First, we only evaluate on relatively elementary benchmarks in deep RL and image classification (MinAtar, five Atari games, MNIST, Fashion-MNIST, and CIFAR-10), leaving larger-scale benchmarks such as ImageNet~\citep{deng2009imagenet} and other domains such as natural language processing to future work. Second, Weight Maximization and its variants rely on changes in outgoing weights to convey credit; whether biological neural circuits implement such a mechanism remains an open hypothesis that requires further support from neuroscience studies.

%% file: paper.bbl
\begin{thebibliography}{71}
\providecommand{\natexlab}[1]{#1}
\providecommand{\url}[1]{\texttt{#1}}
\expandafter\ifx\csname urlstyle\endcsname\relax
  \providecommand{\doi}[1]{doi: #1}\else
  \providecommand{\doi}{doi: \begingroup \urlstyle{rm}\Url}\fi

\bibitem[Rumelhart et~al.(1986)Rumelhart, Hinton, and
  Williams]{rumelhart1986learning}
David~E. Rumelhart, Geoffrey~E. Hinton, and Ronald~J. Williams.
\newblock Learning representations by back-propagating errors.
\newblock \emph{Nature}, 323\penalty0 (6088):\penalty0 533--536, 1986.

\bibitem[LeCun et~al.(2015)LeCun, Bengio, and Hinton]{lecun2015deep}
Yann LeCun, Yoshua Bengio, and Geoffrey Hinton.
\newblock Deep learning.
\newblock \emph{Nature}, 521\penalty0 (7553):\penalty0 436--444, 2015.

\bibitem[Lillicrap et~al.(2020)Lillicrap, Santoro, Marris, Akerman, and
  Hinton]{lillicrap2020backpropagation}
Timothy~P. Lillicrap, Adam Santoro, Luke Marris, Colin~J. Akerman, and Geoffrey
  Hinton.
\newblock Backpropagation and the brain.
\newblock \emph{Nature Reviews Neuroscience}, 21\penalty0 (6):\penalty0
  335--346, 2020.

\bibitem[Lillicrap et~al.(2016)Lillicrap, Cownden, Tweed, and
  Akerman]{lillicrap2016random}
Timothy~P. Lillicrap, Daniel Cownden, Douglas~B. Tweed, and Colin~J. Akerman.
\newblock Random synaptic feedback weights support error backpropagation for
  deep learning.
\newblock \emph{Nature Communications}, 7:\penalty0 13276, 2016.

\bibitem[Bartunov et~al.(2018)Bartunov, Santoro, Richards, Marris, Hinton, and
  Lillicrap]{bartunov2018assessing}
Sergey Bartunov, Adam Santoro, Blake Richards, Luke Marris, Geoffrey~E. Hinton,
  and Timothy Lillicrap.
\newblock Assessing the scalability of biologically-motivated deep learning
  algorithms and architectures.
\newblock In \emph{Advances in Neural Information Processing Systems
  (NeurIPS)}, volume~31, 2018.

\bibitem[Dellaferrera and Kreiman(2022)]{dellaferrera2022error}
Giorgia Dellaferrera and Gabriel Kreiman.
\newblock Error-driven input modulation: Solving the credit assignment problem
  without a backward pass.
\newblock In \emph{International Conference on Machine Learning (ICML)}, pages
  4937--4955, 2022.

\bibitem[Laborieux and Zenke(2022)]{laborieux2022holomorphic}
Axel Laborieux and Friedemann Zenke.
\newblock Holomorphic equilibrium propagation computes exact gradients through
  finite size oscillations.
\newblock In \emph{Advances in Neural Information Processing Systems
  (NeurIPS)}, volume~35, 2022.

\bibitem[Journ{\'e} et~al.(2023)Journ{\'e}, Rodriguez, Guo, and
  Moraitis]{journe2023hebbian}
Adrien Journ{\'e}, Hector~Garcia Rodriguez, Qinghai Guo, and Timoleon Moraitis.
\newblock Hebbian deep learning without feedback.
\newblock In \emph{International Conference on Learning Representations
  (ICLR)}, 2023.

\bibitem[Guan et~al.(2024)Guan, Verch, Voelcker, Jackson, Papernot, and
  Cunningham]{guan2024temporal}
Jonas Guan, Shon~Eduard Verch, Claas Voelcker, Ethan~C. Jackson, Nicolas
  Papernot, and William~A. Cunningham.
\newblock Temporal-difference learning using distributed error signals.
\newblock In \emph{Advances in Neural Information Processing Systems
  (NeurIPS)}, 2024.
\newblock arXiv:2411.03604.

\bibitem[Wu and Ren(2026)]{wu2026local}
Zequan Wu and Mengye Ren.
\newblock Local reinforcement learning with action-conditioned root mean
  squared q-functions.
\newblock In \emph{International Conference on Learning Representations
  (ICLR)}, 2026.
\newblock URL \url{https://arxiv.org/abs/2510.06649}.
\newblock arXiv:2510.06649.

\bibitem[N{\o}kland(2016)]{nokland2016direct}
Arild N{\o}kland.
\newblock Direct feedback alignment provides learning in deep neural networks.
\newblock In \emph{Advances in Neural Information Processing Systems
  (NeurIPS)}, volume~29, 2016.

\bibitem[Launay et~al.(2020)Launay, Poli, Boniface, and
  Krzakala]{launay2020direct}
Julien Launay, Iacopo Poli, Fran{\c{c}}ois Boniface, and Florent Krzakala.
\newblock Direct feedback alignment scales to modern deep learning tasks and
  architectures.
\newblock In \emph{Advances in Neural Information Processing Systems
  (NeurIPS)}, volume~33, 2020.

\bibitem[Hinton(2022)]{hinton2022forward}
Geoffrey Hinton.
\newblock The forward-forward algorithm: Some preliminary investigations.
\newblock \emph{arXiv preprint arXiv:2212.13345}, 2022.

\bibitem[Sun et~al.(2025)Sun, Zhang, He, Wen, Shen, and
  Xie]{sun2025deeperforward}
Liang Sun, Yang Zhang, Weizhao He, Jiajun Wen, Linlin Shen, and Weicheng Xie.
\newblock {DeeperForward}: Enhanced forward-forward training for deeper and
  better performance.
\newblock In \emph{International Conference on Learning Representations
  (ICLR)}, 2025.

\bibitem[Pinchetti et~al.(2025)Pinchetti, Qi, Lokshyn, Emde, M'Charrak, Tang,
  Frieder, Menzat, Oliviers, Bogacz, Lukasiewicz, and
  Salvatori]{pinchetti2025benchmarking}
Luca Pinchetti, Chang Qi, Oleh Lokshyn, Cornelius Emde, Amine M'Charrak, Mufeng
  Tang, Simon Frieder, Bayar Menzat, Gaspard Oliviers, Rafal Bogacz, Thomas
  Lukasiewicz, and Tommaso Salvatori.
\newblock Benchmarking predictive coding networks --- made simple.
\newblock In \emph{International Conference on Learning Representations
  (ICLR)}, 2025.

\bibitem[Innocenti et~al.(2025)Innocenti, Achour, and
  Buckley]{innocenti2025mupc}
Francesco Innocenti, El~Mehdi Achour, and Christopher~L. Buckley.
\newblock {$\mu$PC}: Scaling predictive coding to 100+ layer networks.
\newblock In \emph{Advances in Neural Information Processing Systems
  (NeurIPS)}, 2025.

\bibitem[Barto(1985)]{barto1985learning}
Andrew~G. Barto.
\newblock Learning by statistical cooperation of self-interested neuron-like
  computing elements.
\newblock \emph{Human Neurobiology}, 4\penalty0 (4):\penalty0 229--256, 1985.

\bibitem[Thomas(2011)]{thomas2011policy}
Philip~S. Thomas.
\newblock Policy gradient coagent networks.
\newblock In \emph{Advances in Neural Information Processing Systems
  (NeurIPS)}, pages 1944--1952, 2011.

\bibitem[Kostas et~al.(2020)Kostas, Nota, and Thomas]{kostas2020asynchronous}
James Kostas, Chris Nota, and Philip~S. Thomas.
\newblock Asynchronous coagent networks.
\newblock In \emph{International Conference on Machine Learning (ICML)}, pages
  5426--5435, 2020.

\bibitem[Chung(2021)]{chung2021map}
Stephen Chung.
\newblock {MAP} propagation algorithm: Faster learning with a team of
  reinforcement learning agents.
\newblock In \emph{Advances in Neural Information Processing Systems
  (NeurIPS)}, volume~34, pages 14734--14744, 2021.

\bibitem[Williams(1992)]{williams1992simple}
Ronald~J. Williams.
\newblock Simple statistical gradient-following algorithms for connectionist
  reinforcement learning.
\newblock \emph{Machine Learning}, 8\penalty0 (3--4):\penalty0 229--256, 1992.

\bibitem[Chung and Barto(2022)]{chung2022faster}
Stephen Chung and Andrew Barto.
\newblock Faster learning with a team of reinforcement learning agents.
\newblock In \emph{Reinforcement Learning and Decision Making (RLDM)}, 2022.

\bibitem[Chung(2022)]{chung2022learning}
Stephen Chung.
\newblock Learning by competition of self-interested reinforcement learning
  agents.
\newblock In \emph{Proceedings of the AAAI Conference on Artificial
  Intelligence (AAAI)}, 2022.

\bibitem[Chung(2023{\natexlab{a}})]{chung2023unbiased}
Stephen Chung.
\newblock Unbiased weight maximization.
\newblock \emph{arXiv preprint arXiv:2307.13270}, 2023{\natexlab{a}}.

\bibitem[Loshchilov and Hutter(2019)]{loshchilov2019decoupled}
Ilya Loshchilov and Frank Hutter.
\newblock Decoupled weight decay regularization.
\newblock In \emph{International Conference on Learning Representations
  (ICLR)}, 2019.

\bibitem[Young and Tian(2019)]{young2019minatar}
Kenny Young and Tian Tian.
\newblock {MinAtar}: An {Atari}-inspired testbed for thorough and reproducible
  reinforcement learning experiments.
\newblock \emph{arXiv preprint arXiv:1903.03176}, 2019.

\bibitem[Bellemare et~al.(2013)Bellemare, Naddaf, Veness, and
  Bowling]{bellemare2013arcade}
Marc~G. Bellemare, Yavar Naddaf, Joel Veness, and Michael Bowling.
\newblock The arcade learning environment: An evaluation platform for general
  agents.
\newblock \emph{Journal of Artificial Intelligence Research}, 47:\penalty0
  253--279, 2013.

\bibitem[Bengio et~al.(2013)Bengio, L{\'e}onard, and
  Courville]{bengio2013estimating}
Yoshua Bengio, Nicholas L{\'e}onard, and Aaron Courville.
\newblock Estimating or propagating gradients through stochastic neurons for
  conditional computation.
\newblock \emph{arXiv preprint arXiv:1308.3432}, 2013.

\bibitem[Hubara et~al.(2016)Hubara, Courbariaux, Soudry, El-Yaniv, and
  Bengio]{hubara2016binarized}
Itay Hubara, Matthieu Courbariaux, Daniel Soudry, Ran El-Yaniv, and Yoshua
  Bengio.
\newblock Binarized neural networks.
\newblock In \emph{Advances in Neural Information Processing Systems
  (NeurIPS)}, volume~29, 2016.

\bibitem[LeCun et~al.(1998)LeCun, Bottou, Bengio, and
  Haffner]{lecun1998gradient}
Yann LeCun, L{\'e}on Bottou, Yoshua Bengio, and Patrick Haffner.
\newblock Gradient-based learning applied to document recognition.
\newblock \emph{Proceedings of the IEEE}, 86\penalty0 (11):\penalty0
  2278--2324, 1998.

\bibitem[Xiao et~al.(2017)Xiao, Rasul, and Vollgraf]{xiao2017fashion}
Han Xiao, Kashif Rasul, and Roland Vollgraf.
\newblock Fashion-{MNIST}: A novel image dataset for benchmarking machine
  learning algorithms.
\newblock \emph{arXiv preprint arXiv:1708.07747}, 2017.

\bibitem[Krizhevsky(2009)]{krizhevsky2009learning}
Alex Krizhevsky.
\newblock Learning multiple layers of features from tiny images.
\newblock Technical report, University of Toronto, 2009.

\bibitem[Ioffe and Szegedy(2015)]{ioffe2015batch}
Sergey Ioffe and Christian Szegedy.
\newblock Batch normalization: Accelerating deep network training by reducing
  internal covariate shift.
\newblock In \emph{International Conference on Machine Learning (ICML)}, pages
  448--456, 2015.

\bibitem[Turrigiano and Nelson(2004)]{turrigiano2004homeostatic}
Gina~G. Turrigiano and Sacha~B. Nelson.
\newblock Homeostatic plasticity in the developing nervous system.
\newblock \emph{Nature Reviews Neuroscience}, 5\penalty0 (2):\penalty0 97--107,
  2004.

\bibitem[Triesch(2005)]{triesch2005gradient}
Jochen Triesch.
\newblock A gradient rule for the plasticity of a neuron's intrinsic
  excitability.
\newblock In \emph{Artificial Neural Networks: Biological Inspirations
  (ICANN)}, volume 3696 of \emph{Lecture Notes in Computer Science}, pages
  65--70. Springer, 2005.

\bibitem[Kingma and Ba(2015)]{kingma2015adam}
Diederik~P. Kingma and Jimmy Ba.
\newblock Adam: A method for stochastic optimization.
\newblock In \emph{International Conference on Learning Representations
  (ICLR)}, 2015.

\bibitem[Rastegari et~al.(2016)Rastegari, Ordonez, Redmon, and
  Farhadi]{rastegari2016xnor}
Mohammad Rastegari, Vicente Ordonez, Joseph Redmon, and Ali Farhadi.
\newblock {XNOR-Net}: {ImageNet} classification using binary convolutional
  neural networks.
\newblock In \emph{European Conference on Computer Vision (ECCV)}, pages
  525--542, 2016.

\bibitem[Schulman et~al.(2017)Schulman, Wolski, Dhariwal, Radford, and
  Klimov]{schulman2017proximal}
John Schulman, Filip Wolski, Prafulla Dhariwal, Alec Radford, and Oleg Klimov.
\newblock Proximal policy optimization algorithms.
\newblock \emph{arXiv preprint arXiv:1707.06347}, 2017.

\bibitem[He et~al.(2016)He, Zhang, Ren, and Sun]{he2016deep}
Kaiming He, Xiangyu Zhang, Shaoqing Ren, and Jian Sun.
\newblock Deep residual learning for image recognition.
\newblock In \emph{Proceedings of the IEEE Conference on Computer Vision and
  Pattern Recognition (CVPR)}, pages 770--778, 2016.

\bibitem[Lin et~al.(2014)Lin, Chen, and Yan]{lin2014network}
Min Lin, Qiang Chen, and Shuicheng Yan.
\newblock Network in network.
\newblock In \emph{International Conference on Learning Representations
  (ICLR)}, 2014.

\bibitem[Ye et~al.(2020)Ye, Liu, Sun, Shi, Zhao, Wu, Yu, Yang, Wu, Guo, Chen,
  Yin, Zhang, Shi, Wang, Fu, Yang, and Huang]{ye2020mastering}
Deheng Ye, Zhao Liu, Mingfei Sun, Bei Shi, Peilin Zhao, Hao Wu, Hongsheng Yu,
  Shaojie Yang, Xipeng Wu, Qingwei Guo, Qiaobo Chen, Yinyuting Yin, Hao Zhang,
  Tengfei Shi, Liang Wang, Qiang Fu, Wei Yang, and Lanxiao Huang.
\newblock Mastering complex control in {MOBA} games with deep reinforcement
  learning.
\newblock In \emph{Proceedings of the AAAI Conference on Artificial
  Intelligence}, volume~34, pages 6672--6679, 2020.

\bibitem[Ba et~al.(2016)Ba, Kiros, and Hinton]{ba2016layer}
Jimmy~Lei Ba, Jamie~Ryan Kiros, and Geoffrey~E. Hinton.
\newblock Layer normalization.
\newblock \emph{arXiv preprint arXiv:1607.06450}, 2016.

\bibitem[Narendra and Thathachar(1974)]{narendra1974learning}
Kumpati~S. Narendra and Mandayam A.~L. Thathachar.
\newblock Learning automata---a survey.
\newblock \emph{IEEE Transactions on Systems, Man, and Cybernetics},
  SMC-4\penalty0 (4):\penalty0 323--334, 1974.

\bibitem[Klopf(1982)]{klopf1982hedonistic}
A.~Harry Klopf.
\newblock \emph{The Hedonistic Neuron: A Theory of Memory, Learning, and
  Intelligence}.
\newblock Hemisphere Publishing Corporation, 1982.

\bibitem[Thomas and Barto(2011)]{thomas2011conjugate}
Philip~S. Thomas and Andrew~G. Barto.
\newblock Conjugate {Markov} decision processes.
\newblock In \emph{International Conference on Machine Learning (ICML)}, pages
  137--144, 2011.

\bibitem[Zini et~al.(2020)Zini, Pedramfar, Riemer, Moradipari, and
  Liu]{zini2020coagent}
Modjtaba~Shokrian Zini, Mohammad Pedramfar, Matthew Riemer, Ahmadreza
  Moradipari, and Miao Liu.
\newblock Coagent networks revisited.
\newblock \emph{arXiv preprint arXiv:2001.10474}, 2020.

\bibitem[Gupta et~al.(2021)Gupta, Mihucz, Schlegel, Kostas, Thomas, and
  White]{gupta2021structural}
Dhawal Gupta, G{\'a}bor Mihucz, Matthew Schlegel, James Kostas, Philip~S.
  Thomas, and Martha White.
\newblock Structural credit assignment in neural networks using reinforcement
  learning.
\newblock In \emph{Advances in Neural Information Processing Systems
  (NeurIPS)}, volume~34, 2021.

\bibitem[Chung(2023{\natexlab{b}})]{chung2023coordinated}
Stephen Chung.
\newblock Structural credit assignment with coordinated exploration.
\newblock \emph{arXiv preprint arXiv:2307.13256}, 2023{\natexlab{b}}.

\bibitem[Kostas et~al.(2023)Kostas, Jordan, Chandak, Theocharous, Gupta, White,
  da~Silva, and Thomas]{kostas2023generalized}
James~E. Kostas, Scott~M. Jordan, Yash Chandak, Georgios Theocharous, Dhawal
  Gupta, Martha White, Bruno~Castro da~Silva, and Philip~S. Thomas.
\newblock Coagent networks: Generalized and scaled.
\newblock \emph{arXiv preprint arXiv:2305.09838}, 2023.

\bibitem[Selfridge(1988)]{selfridge1988pandemonium}
Oliver~G. Selfridge.
\newblock Pandemonium: A paradigm for learning.
\newblock In \emph{Neurocomputing: Foundations of Research}, pages 115--122.
  MIT Press, 1988.

\bibitem[Holland(1985)]{holland1985properties}
John~H. Holland.
\newblock Properties of the bucket brigade.
\newblock In \emph{Proceedings of the 1st International Conference on Genetic
  Algorithms}, pages 1--7, 1985.

\bibitem[Courbariaux et~al.(2015)Courbariaux, Bengio, and
  David]{courbariaux2015binaryconnect}
Matthieu Courbariaux, Yoshua Bengio, and Jean-Pierre David.
\newblock {BinaryConnect}: Training deep neural networks with binary weights
  during propagations.
\newblock In \emph{Advances in Neural Information Processing Systems
  (NeurIPS)}, volume~28, 2015.

\bibitem[Yin et~al.(2019)Yin, Lyu, Zhang, Osher, Qi, and
  Xin]{yin2019understanding}
Penghang Yin, Jiancheng Lyu, Shuai Zhang, Stanley Osher, Yingyong Qi, and Jack
  Xin.
\newblock Understanding straight-through estimator in training activation
  quantized neural nets.
\newblock In \emph{International Conference on Learning Representations
  (ICLR)}, 2019.

\bibitem[Hafner et~al.(2025)Hafner, Pasukonis, Ba, and
  Lillicrap]{hafner2025mastering}
Danijar Hafner, Jurgis Pasukonis, Jimmy Ba, and Timothy Lillicrap.
\newblock Mastering diverse control tasks through world models.
\newblock \emph{Nature}, 640:\penalty0 647--653, 2025.

\bibitem[Schulman et~al.(2016)Schulman, Moritz, Levine, Jordan, and
  Abbeel]{schulman2016high}
John Schulman, Philipp Moritz, Sergey Levine, Michael Jordan, and Pieter
  Abbeel.
\newblock High-dimensional continuous control using generalized advantage
  estimation.
\newblock In \emph{International Conference on Learning Representations
  (ICLR)}, 2016.

\bibitem[Huo et~al.(2018)Huo, Gu, Yang, and Huang]{huo2018decoupled}
Zhouyuan Huo, Bin Gu, Qian Yang, and Heng Huang.
\newblock Decoupled parallel backpropagation with convergence guarantee.
\newblock In \emph{Proceedings of the 35th International Conference on Machine
  Learning (ICML)}, pages 2098--2106, 2018.

\bibitem[Narayanan et~al.(2019)Narayanan, Harlap, Phanishayee, Seshadri,
  Devanur, Ganger, Gibbons, and Zaharia]{narayanan2019pipedream}
Deepak Narayanan, Aaron Harlap, Amar Phanishayee, Vivek Seshadri, Nikhil~R.
  Devanur, Gregory~R. Ganger, Phillip~B. Gibbons, and Matei Zaharia.
\newblock {PipeDream}: Generalized pipeline parallelism for {DNN} training.
\newblock In \emph{Proceedings of the 27th ACM Symposium on Operating Systems
  Principles (SOSP)}, pages 1--15, 2019.

\bibitem[Yang et~al.(2021)Yang, Zhang, Li, R{\'e}, Aberger, and
  Sa]{yang2021pipemare}
Bowen Yang, Jian Zhang, Jonathan Li, Christopher R{\'e}, Christopher~R.
  Aberger, and Christopher~De Sa.
\newblock {PipeMare}: Asynchronous pipeline parallel {DNN} training.
\newblock In \emph{Proceedings of Machine Learning and Systems (MLSys)},
  volume~3, 2021.

\bibitem[Sutton and Barto(2018)]{sutton2018reinforcement}
Richard~S. Sutton and Andrew~G. Barto.
\newblock \emph{Reinforcement Learning: An Introduction}.
\newblock MIT Press, 2nd edition, 2018.

\bibitem[Gerstner et~al.(2018)Gerstner, Lehmann, Liakoni, Corneil, and
  Brea]{gerstner2018eligibility}
Wulfram Gerstner, Marco Lehmann, Vasiliki Liakoni, Dane Corneil, and Johanni
  Brea.
\newblock Eligibility traces and plasticity on behavioral time scales:
  Experimental support of neohebbian three-factor learning rules.
\newblock \emph{Frontiers in Neural Circuits}, 12:\penalty0 53, 2018.

\bibitem[Weber et~al.(2019)Weber, Heess, Buesing, and Silver]{weber2019credit}
Th{\'e}ophane Weber, Nicolas Heess, Lars Buesing, and David Silver.
\newblock Credit assignment techniques in stochastic computation graphs.
\newblock In \emph{International Conference on Artificial Intelligence and
  Statistics (AISTATS)}, pages 2650--2660, 2019.

\bibitem[Scellier and Bengio(2017)]{scellier2017equilibrium}
Benjamin Scellier and Yoshua Bengio.
\newblock Equilibrium propagation: Bridging the gap between energy-based models
  and backpropagation.
\newblock \emph{Frontiers in Computational Neuroscience}, 11:\penalty0 24,
  2017.

\bibitem[Whittington and Bogacz(2017)]{whittington2017approximation}
James C.~R. Whittington and Rafal Bogacz.
\newblock An approximation of the error backpropagation algorithm in a
  predictive coding network with local {Hebbian} synaptic plasticity.
\newblock \emph{Neural Computation}, 29\penalty0 (5):\penalty0 1229--1262,
  2017.

\bibitem[Roelfsema and van Ooyen(2005)]{roelfsema2005attention}
Pieter~R. Roelfsema and Arjen van Ooyen.
\newblock Attention-gated reinforcement learning of internal representations
  for classification.
\newblock \emph{Neural Computation}, 17\penalty0 (10):\penalty0 2176--2214,
  2005.

\bibitem[Pozzi et~al.(2020)Pozzi, Bohte, and Roelfsema]{pozzi2020attention}
Isabella Pozzi, Sander Bohte, and Pieter Roelfsema.
\newblock Attention-gated brain propagation: How the brain can implement
  reward-based error backpropagation.
\newblock In \emph{Advances in Neural Information Processing Systems
  (NeurIPS)}, volume~33, 2020.

\bibitem[Ren et~al.(2023)Ren, Kornblith, Liao, and Hinton]{ren2023scaling}
Mengye Ren, Simon Kornblith, Renjie Liao, and Geoffrey Hinton.
\newblock Scaling forward gradient with local losses.
\newblock In \emph{International Conference on Learning Representations
  (ICLR)}, 2023.

\bibitem[Bienenstock et~al.(1982)Bienenstock, Cooper, and
  Munro]{bienenstock1982theory}
Elie~L. Bienenstock, Leon~N. Cooper, and Paul~W. Munro.
\newblock Theory for the development of neuron selectivity: Orientation
  specificity and binocular interaction in visual cortex.
\newblock \emph{The Journal of Neuroscience}, 2\penalty0 (1):\penalty0 32--48,
  1982.

\bibitem[Zenke et~al.(2017)Zenke, Gerstner, and Ganguli]{zenke2017temporal}
Friedemann Zenke, Wulfram Gerstner, and Surya Ganguli.
\newblock The temporal paradox of {Hebbian} learning and homeostatic
  plasticity.
\newblock \emph{Current Opinion in Neurobiology}, 43:\penalty0 166--176, 2017.

\bibitem[Stemmler and Koch(1999)]{stemmler1999how}
Martin Stemmler and Christof Koch.
\newblock How voltage-dependent conductances can adapt to maximize the
  information encoded by neuronal firing rate.
\newblock \emph{Nature Neuroscience}, 2\penalty0 (6):\penalty0 521--527, 1999.

\bibitem[Triesch(2007)]{triesch2007synergies}
Jochen Triesch.
\newblock Synergies between intrinsic and synaptic plasticity mechanisms.
\newblock \emph{Neural Computation}, 19\penalty0 (4):\penalty0 885--909, 2007.

\bibitem[Deng et~al.(2009)Deng, Dong, Socher, Li, Li, and
  Fei-Fei]{deng2009imagenet}
Jia Deng, Wei Dong, Richard Socher, Li-Jia Li, Kai Li, and Li~Fei-Fei.
\newblock {ImageNet}: A large-scale hierarchical image database.
\newblock In \emph{Proceedings of the IEEE Conference on Computer Vision and
  Pattern Recognition (CVPR)}, pages 248--255, 2009.

\end{thebibliography}
